\documentclass[11pt,letterpaper]{article}

\usepackage[margin=1in]{geometry}
\usepackage[T1]{fontenc}
\usepackage{newtxtext}
\usepackage{amsmath,amssymb,amsthm}
\usepackage{thm-restate}
\usepackage{graphicx}
\usepackage{subcaption}
\usepackage{enumitem}
\usepackage{microtype}
\usepackage[round,authoryear]{natbib}
\usepackage{xcolor}
\definecolor{linkblue}{HTML}{204B71}
\usepackage[colorlinks,allcolors=linkblue,hypertexnames=false]{hyperref}
\hypersetup{
  pdftitle={Retain-Forget Limits and Tradeoffs in Machine Unlearning with Partial Information},
  pdfauthor={Xiwei Cheng, Ilan Shomorony, Han Zhao},
  pdflang={en-US}
}

\setlist{nosep,topsep=5pt,itemsep=3pt}
\allowdisplaybreaks[1]

\newtheorem{lemma}{Lemma}
\newtheorem{proposition}{Proposition}
\newtheorem{corollary}{Corollary}

\newtheorem{example}{Example}
\newtheorem{remark}{Remark}

\usepackage{amsmath,amsfonts,bm}

\def\eqref#1{equation~\ref{#1}}

\def\1{\bm{1}}

\DeclareMathAlphabet{\mathsfit}{\encodingdefault}{\sfdefault}{m}{sl}
\SetMathAlphabet{\mathsfit}{bold}{\encodingdefault}{\sfdefault}{bx}{n}

\def\gD{{\mathcal{D}}}

\def\gF{{\mathcal{F}}}

\def\gI{{\mathcal{I}}}

\def\gU{{\mathcal{U}}}

\def\gW{{\mathcal{W}}}
\def\gX{{\mathcal{X}}}
\def\gY{{\mathcal{Y}}}

\def\sR{{\mathbb{R}}}

\newcommand{\E}{\mathbb{E}}

\newcommand{\R}{\mathbb{R}}

\newcommand{\KL}{D_{\mathrm{KL}}}

\DeclareMathOperator*{\argmin}{arg\,min}

\newcommand{\nm}[1]{\left\|{#1}\right\|}

\providecommand{\set}{}
\renewcommand{\set}[1]{\left\{{#1}\right\}}

\def\relu{\text{ReLU}}

\def\info{{I_\gF}}

\newcommand{\util}{{\mathrm{r}}}
\newcommand{\priv}{{\mathrm{f}}}

\newcommand{\fit}{\varepsilon}
\newcommand{\amb}{\mathsf{A}}
\newcommand{\base}{\mathsf{B}}
\newcommand{\risk}{\mathsf{R}}

\newcommand{\tarutil}{\mu}
\newcommand{\tarpriv}{\nu}

\title{\huge\bfseries Retain-Forget Limits and Tradeoffs\\
  in Machine Unlearning with Partial Information}
\author{
  \begin{tabular}{@{}c@{\hspace{2em}}c@{\hspace{2em}}c@{}}
    Xiwei Cheng & Ilan Shomorony & Han Zhao \\[2pt]
    \small\href{mailto:xiweic2@illinois.edu}{\texttt{xiweic2@illinois.edu}} &
    \small\href{mailto:ilans@illinois.edu}{\texttt{ilans@illinois.edu}} &
    \small\href{mailto:hanzhao@illinois.edu}{\texttt{hanzhao@illinois.edu}} \\[7pt]
    \multicolumn{3}{c}{\normalsize University of Illinois Urbana-Champaign}
  \end{tabular}
}
\date{}

\begin{document}

\maketitle

\begin{abstract}
\setlength{\parfillskip}{0pt plus 0.75\linewidth}
\noindent Machine unlearning is commonly framed as an approximation to retraining on the retained data. While prior literature typically characterizes unlearning as a tradeoff between computational efficiency and accuracy, this work reframes the task as an optimization problem constrained by \emph{partial information}, i.e., the limited knowledge of the retained dataset available to the unlearning algorithm through the algorithm input, such as the original model, forgetting data, local Hessian of the training loss, and subset of retained data, but not the full retained data. We formalize the resulting ambiguity through the set of feasible datasets consistent with the same partial information, and define \emph{retain-set excess risk} and \emph{forget-set unlearning risk}, which measure the gap between an unlearned model and the retraining oracle on the retained and forgetting data respectively. For least-squares regression, we decompose both risks into algorithm-dependent fitting terms and algorithm-independent ambiguity floors. We then construct a two-layer ReLU example, showing that both ambiguity floors scale as $\Omega(k)$, where $k$ is the forget-set size, even when the algorithm utilizes the original model, the forget set, and local Hessian. We further show that the retain and forget fitting objectives need not share a minimizer, yielding a Pareto tradeoff between the two goals. Finally, for representative first- and second-order unlearning methods, we derive matching $O(k)$ risk upper bounds under suitable regularity conditions and analyze their tradeoff between retain and forget.

\end{abstract}

\section{Introduction} \label{sec:intro}
Modern machine learning systems are trained on large-scale datasets that often contain sensitive or user-specific information. Regulations such as GDPR \citep{GDPR} and CCPA \citep{goldman2020introduction} require models to remove the influence of specific samples upon request, motivating the rapidly growing field of \emph{machine unlearning}~\citep{bourtoule2021machine,xu2023survey,nguyen2025survey}, whose goal is to eliminate the influence of a forgetting dataset from a trained model.

The natural gold standard is \emph{retraining from scratch} on the retained dataset, which provably removes the deleted data but is computationally prohibitive and requires full access to the retained data. Consequently, the literature has largely framed machine unlearning as a three-way tradeoff between efficiency, efficacy, and accuracy \citep{hayes2025inexact}, and has focused on \emph{approximate unlearning} algorithms \citep{guo2020certified, golatkar2020eternal, izzo2021approximate, graves2021amnesiac, thudi2022unrolling} that approximate the retrained model at much lower computational cost.

We argue that this efficiency-centric view is incomplete and propose a complementary perspective: unlearning should be regarded as an \emph{optimization problem constrained by partial information}, which refers to the limited knowledge of the retained dataset available to the unlearning algorithm through the algorithm input. This limitation originates from two main sources:
(1) \textbf{Computational efficiency.} Approximate unlearners such as Newton's method \citep{guo2020certified,izzo2021approximate} and Fisher forgetting \citep{golatkar2020eternal} bypass the cost of optimizing over the full retained dataset by using local second-order approximations at the original model, which require only the local Hessian rather than the data itself. (2) \textbf{Incomplete data access.} In large language model unlearning \citep{liu2025rethinking} and federated learning \citep{liu2024survey}, unlearning algorithms often lack the full retained dataset due to privacy or storage constraints. More extreme settings include zero-shot unlearning, where only the original weights and the target class are available \citep{kravets2025zero}, and in-context unlearning, which has only black-box access to the model \citep{pawelczyk2024context}. We defer a detailed discussion of related works to Appendix~\ref{app:related-works}.

In this work, we rigorously investigate the information-theoretic hardness of unlearning with partial information.
Specifically, we consider an unlearning algorithm $\gU$ whose access to the training dataset is restricted to a prescribed collection of observations. Let $\gX \subseteq \sR^d$ and $\gY \subseteq \sR$ denote the feature and label spaces, and let $\gD \subseteq (\gX \times \gY)^n$ be the class of admissible datasets containing $n$ training samples. Consider a prescribed collection of observation functions $\gF = \set{f_1, \ldots, f_m}$, where each $f \in \gF$ maps $\gD$ to $\sR$ and extracts a scalar-valued observation from a dataset\footnote{Although each observation function is defined on the whole training dataset, our paper concerns the partial information about the retained dataset. This is because our gold standard, the model retrained on the retained dataset, does not depend on the forgetting dataset. Observations computed from the whole training dataset (e.g., the original model and the Hessian of the full loss) are nevertheless informative, as they implicitly carry information about the retained dataset. For example, combined with the forgetting dataset, they reveal the gradient and Hessian of the loss of the retained dataset at the original model.}. For each dataset $D \in \gD$, we define the information extracted through $\gF$ as the indexed collection of observations\footnote{For example, including the coordinate projections $D\mapsto(x_i)_j$ for $j\in\set{1,\ldots,d}$ and $D\mapsto y_i$ in $\gF$ can encode the $i$-th training sample in $\gI_{\gF}(D)$. Similarly, the original model $w^\star(D)$ trained on $D$ can be encoded by including $f_{a}(D):=[w^\star(D)]_{a}$ in $\gF$ for every parameter index $a$, and the Hessian at the original model $w^\star(D)$ can be encoded by including $f_{ab}(D):=[\nabla_w^2 L(w^\star(D);D)]_{ab}$ in $\gF$ for all parameter indices $a,b$.}:
\begin{equation}
    \gI_{\gF}(D) := \bigl(f_1(D),\ldots,f_m(D)\bigr).
\end{equation}
For a restricted collection $\gF$, the resulting observations may not uniquely determine the underlying training dataset, i.e., distinct datasets $D,D'\in\gD$ can produce the same input $\gI_{\gF}(D)=\gI_{\gF}(D')$ to the unlearning algorithm $\gU$. We refer to this inability to distinguish datasets using the available observations as dataset ambiguity. Given an observed input $\info$, we define the set of feasible datasets $S(\info)$ as all admissible datasets that could have produced these observations:
\begin{equation}
    S(\info) := \set{D \in \gD : \gI_{\gF}(D) = \info}
\end{equation}
Every dataset in $S(\info)$ is compatible with the same input to the unlearner $\gU$. Consequently, $\gU(\info)$ must induce the same distribution over unlearned models for all such datasets, even when $\gU$ is randomized. However, the retraining targets associated with different feasible datasets may differ, potentially creating an obstruction to matching the retrained reference uniformly over $S(\info)$.

For a dataset $D=\set{(x_i,y_i)}_{i=1}^n\in\gD$, consider a forgetting subset $D_f \subset D$ whose influence we wish to remove from the original model $w^\star \in \argmin L(w;D)$ trained on $D$. We formally characterize the cost of partial information by splitting the approximation of retrained model into two complementary aspects: (1) {\bf Retained empirical excess risk}. Since a retrained model achieves the empirical loss $\min_{w} L(w; D_r)$ on the retained dataset $D_r := D \setminus D_f$, an unlearning algorithm should match this loss as closely as possible. For a randomized unlearning algorithm $\gU$ that takes information $\info$ as input and outputs a model distribution, we formalize it through the \emph{retain-set excess risk} (retain risk):
\begin{equation}
    \risk_\util(\info)
    \;:=\;
    \min_{\gU} \max_{D \in S(\info)} \E_{w_u \sim \gU(\info)}\bigl[L(w_u; D_r) - \min_{w} L(w; D_r)\bigr],
\end{equation}
(2) {\bf Forget-set retraining discrepancy}. Since the ideal unlearned model should behave like the retrained reference model, we measure the prediction discrepancy between them on the forget data inputs. We formalize it through the \emph{forget-set unlearning risk} (forget risk):
\begin{equation}
    \risk_\priv(\info)
    \;:=\;
    \min_{\gU} \max_{D \in S(\info)} \E_{w_u \sim \gU(\info)} \sum_{(X_i, Y_i) \in D_f} \ell \bigl(\phi_{w_u}(X_i); \phi_{w_r(D_r)}(X_i)\bigr),
\end{equation}
where \(w_r(D_r) := \argmin_w L(w;D_r)\) denotes the retrained model\footnote{\label{fn:tie-break} We slightly abuse the notation here as $\argmin_w L(w;D_r)$ is a non-empty set of minimizers. We can focus on any of the optimal models and apply any tie-breaker to formally define the retrained model as a deterministic function of $D_r$. In the examples of this work, it suffices to use the minimum $L_2$-norm as the tie-breaker.} and $\ell(\phi_{w_1}(X);\phi_{w_2}(X))$ measures the discrepancy between the predictions of two models on input $X$. We note that both risks are the worst-case losses by choosing an adversarial feasible dataset consistent with the information $\info$.

\subsection{Our Contributions}
\paragraph{Bias--variance decomposition of retain and forget risks (Section~\ref{sec:decomp}).}
For least-squares regression, we apply Yao's minimax principle to convert the min-max formulation into a maximin over distributions of feasible datasets, and decompose each risk into an algorithm-dependent \emph{fitting loss} and an algorithm-independent \emph{ambiguity floor} (Propositions~\ref{prop:util_risk_decomp} and~\ref{prop:priv_risk_decomp}). The fitting loss measures how well the unlearned model tracks the conditional mean over feasible datasets, while the ambiguity floor captures the irreducible label/prediction variance induced by partial information.

\paragraph{$\Omega(k)$ lower bounds via a hardness construction (Section~\ref{sec:lowerbound}).}
Denote $k:=|D_f|$. We construct a two-layer ReLU least-squares example (Example~\ref{exmp:least_squares}) in which all feasible datasets share the same original model, the same forgetting set, and the same local curvature at the original optimum, yet correspond to genuinely different retrained models. For this construction, we prove in Theorem~\ref{thm:least_squares:example} that
\begin{equation}
    \risk_\util(\info) \;\ge\; \tfrac{23}{8}k, \qquad \risk_\priv(\info) \;\ge\; 25k,
\end{equation}
showing that both ambiguity floors scale as $\Omega(k)$ even when the unlearning algorithm has access to the original weights, the forget set, and the full Hessian, thus exact unlearning is impossible.

\paragraph{Pareto tradeoff between retain and forget (Section~\ref{sec:moo}).}
We show that for nonlinear models, the retain and forget fitting losses generally do \emph{not} share a common minimizer. We illustrate this on a constant-ReLU toy example and on the hardness construction in Example~\ref{exmp:least_squares}, where the retain-optimal and forget-optimal weights differ and the Pareto tradeoffs exist. This suggests that single-objective unlearning is insufficient under partial information and motivates multi-objective optimization as a natural algorithmic framework \citep{jin2025unlearning,zhou2025efficient,reisizadeh2026blur}.

\paragraph{Matching $O(k)$ upper bounds for canonical algorithms (Section~\ref{sec:upperbound}).}
We complement the lower bounds with a generic $O(k)$ upper bound for the trivial unlearner that returns the original model (Theorem~\ref{thm:upper}). Together with the $\Omega(k)$ lower bound, these results establish that the linear-in-$k$ risk is order-tight for unlearning under partial information. For the original model, $\ell_2$-regularized Negative Gradient and Newton's method, we also analyze their tradeoff between retain and forget.

\section{Preliminaries} \label{sec:prem}
Consider a model $\phi_w(\cdot)$ parameterized by weights $w \in \gW$ in a compact hypothesis class $\gW$, and a loss function $\ell(\phi_w(x); y)$. We define the ReLU function $\relu(x) = \max\set{0,x}$. The cumulative empirical loss on the dataset $D$ is defined as $L(w; D) := \sum_{(x,y) \in D} \ell(\phi_w(x); y)$. Note that the loss function is a cumulative sum and is not normalized by the dataset size.
We further assume that $D \mapsto \phi_{w_r(D_r)}(X)$ is continuous on $S(\info)$ for all fixed $X$. This work mainly focuses on least squares regression, with the extension to binary classification discussed in Appendix~\ref{app:util-priv-risk-decomp-binary-classification}. We use squared loss:
\begin{equation}
    \ell(\phi_w(x);y) = (\phi_w(x) - y)^2.
\end{equation}
We allow $\gU$ to be randomized, thus $\gU(\info)$ denotes a distribution over weights, and $w_u \sim \gU(\info)$ denotes the model weights sampled from this distribution. A weight $w_u \in \gW$ is \emph{Pareto-optimal} for the retain and forget objectives $\bigl(\fit_\util, \fit_\priv\bigr)$ if no $w_u' \in \gW$ satisfies $\fit_\util(w_u') \leq \fit_\util(w_u)$ and $\fit_\priv(w_u') \leq \fit_\priv(w_u)$ with at least one strict inequality, and the \emph{Pareto front} is the set of all such Pareto-optimal points.

We assume the number of training samples $n$ and the size of the forgetting dataset $k := |D_f|$ are fixed. We assume the set of feasible datasets $S(\info) \subset \sR^{n(d+1)}$ is compact, and $L(w; D)$ is jointly continuous on $\gW \times S(\info)$. We denote $\Delta(S(\info))$ as the set of probability distributions over this set, and $P \in \Delta(S(\info))$ as a probability distribution of feasible datasets. For all $1 \le i \le n$, let $P_{X_i}$ and $P_{Y_i}$ denote the marginal distributions of the $i$-th sample $x_i$ and label $y_i$, respectively. We denote the Dirac point mass by $\delta(\cdot)$. We denote the $\ell_2$ norm by $\nm{\cdot}$ and employ standard asymptotic notation.

\section{Decomposition of Retain and Forget Risks} \label{sec:decomp}
In this section, we decompose the retain and forget risks respectively into (i) a non-negative fitting loss on the unlearned model, and (ii) an unlearning-independent ambiguity floor caused by partial information. First, we invoke Yao's Minimax Principle \citep{yao1977probabilistic} to convert the min-max problems over randomized unlearning algorithms $\gU$ in retain and forget risks into tractable max-min problems over distributions of feasible datasets and deterministic models. Lemma~\ref{lem:yao_minimax} is a direct application of Yao's Minimax Principle and the proof is deferred to Appendix~\ref{app:proof:lem:yao_minimax}.

\begin{restatable}[Min-max to max-min reformulation]{lemma}{minmax}\label{lem:yao_minimax}
Let $\Delta(S(\info))$ denote the set of probability distributions over the feasible set $S(\info)$. Then, the retain risk and the forget risk satisfy
\begin{align}
    \risk_\util(\info)
    &= \max_{P \in \Delta(S(\info))} \min_{w_u} \E_{D \sim P}\bigl[L(w_u; D_r) - \min_{w} L(w; D_r)\bigr], \\
    \risk_\priv(\info)
    &= \max_{P \in \Delta(S(\info))} \min_{w_u} \E_{D \sim P} \sum_{(X_i, Y_i) \in D_f} \ell \bigl(\phi_{w_u}(X_i); \phi_{w_r(D_r)}(X_i)\bigr) .
\end{align}
se\end{restatable}

We begin with decomposing the retain risk. Since partial information creates ambiguity over the datasets, the distribution $P$ can be supported on multiple feasible datasets, all of which are consistent with the same partial information. To build intuition, consider two feasible datasets $D^{(1)},D^{(2)} \in S(\info)$ with the same retained data $x_i$ but distinct labels $y_i^{(1)}$ and $y_i^{(2)}$. Any unlearned model $w_u$ must produce the same prediction on $x_i$, therefore cannot fit both labels $y_i^{(1)}$ and $y_i^{(2)}$. In such a scenario, the optimal unlearned model should approximate the mean value of the labels, while the variance is irreducible. We formalize this intuition in Proposition~\ref{prop:util_risk_decomp}, and the proof is deferred to Appendix~\ref{app:proof:prop:util_risk_decomp}.

\begin{restatable}[Retain risk decomposition]{proposition}{utilriskdecomp}\label{prop:util_risk_decomp}
In least squares regression, for every $P \in \Delta(S(\info))$ and each retained index $i$, define the conditional mean of the label as $\tarutil_i(x|P) := \E_{D \sim P}[Y_i \mid X_i=x]$.
Then, the retain risk can be decomposed as
\begin{equation}
    \risk_\util(\info) \;=\; \max_{P \in \Delta(S(\info))} \left( \min_{w_u} \fit_\util(w_u;P) + \amb_\util(P) - \base_\util(P) \right),
\end{equation}
where the three terms are defined respectively as
\begin{align}
    \fit_\util(w_u;P) &\;:=\; \E_{D \sim P} \sum_{(X_i, Y_i) \in D_r} \left[\bigl(\phi_{w_u}(X_i) - \tarutil_i(X_i|P)\bigr)^2\right], \\
    \amb_\util(P) &\;:=\;  \E_{D \sim P} \sum_{(X_i, Y_i) \in D_r} \left[\bigl(Y_i - \tarutil_i(X_i|P)\bigr)^2\right],
    \quad \base_\util(P) \;:=\; \E_{D \sim P}\!\left[\min_w L(w; D_r)\right].
\end{align}
\end{restatable}

Here, $\fit_\util(w_u;P)$ is an unlearning-dependent fitting loss of the unlearned model $\phi_{w_u}(\cdot)$ to the mean label $\tarutil_i(\cdot|P)$; while $\amb_\util(P)$ and $\base_\util(P)$ are unlearning-independent: the former is the label variance under dataset distribution $P$ and the latter is the expected retrained approximation error. We emphasize that $\amb_\util(P)$ does not capture label noise from the data-generating process: each feasible dataset has deterministic labels, and $P$ is a distribution over the feasible datasets arising from Lemma~\ref{lem:yao_minimax}. Hence, $\amb_\util(P)$ quantifies the unlearner's uncertainty about the retained labels under restricted information. We show that forget risk accepts a similar decomposition, with the proof deferred to Appendix~\ref{app:proof:prop:priv_risk_decomp}.

\begin{restatable}[Forget risk decomposition]{proposition}{privriskdecomp}\label{prop:priv_risk_decomp}
In least squares regression, for every $P \in \Delta(S(\info))$ and each forgetting index $i$, denote the retrained model $w_r(D_r)=\argmin_w L(w;D_r)$ and define the conditional mean prediction of the retrained model as $\tarpriv_i(x|P) := \E_{D \sim P}[\phi_{w_r(D_r)}(x) \mid X_i=x]$. Then, the forget risk can be decomposed as
\begin{equation}
    \risk_\priv(\info) \;=\; \max_{P \in \Delta(S(\info))} \left( \min_{w_u} \fit_\priv(w_u;P) + \amb_\priv(P)\right),
\end{equation}
where the two terms are defined respectively as
\begin{align}
    \fit_\priv(w_u;P) &\;:=\; \E_{D \sim P} \sum_{(X_i, Y_i) \in D_f} \left[\bigl(\phi_{w_u}(X_i) - \tarpriv_i(X_i|P)\bigr)^2\right], \\
    \amb_\priv(P) &\;:=\;  \E_{D \sim P} \sum_{(X_i, Y_i) \in D_f} \left[\bigl(\phi_{w_r(D_r)}(X_i) - \tarpriv_i(X_i|P)\bigr)^2\right].
\end{align}
\end{restatable}
Similar to Proposition~\ref{prop:util_risk_decomp}, $\fit_\priv(w_u;P)$ is an unlearning-dependent fitting loss of the unlearned model $\phi_{w_u}(\cdot)$ to the mean prediction of the retrained model $\tarpriv_i(\cdot|P)$; while $\amb_\priv(P)$ is the prediction variance of the retrained model $w_r(D_r)$ on the forgetting data, under dataset distribution $P$.

Combining Propositions~\ref{prop:util_risk_decomp} and \ref{prop:priv_risk_decomp}, we note that for any fixed dataset distribution $P \in \Delta(S(\info))$, the retain and forget risks can be decomposed into two parts:
\begin{itemize}
    \item Fitting losses $\fit_\util$/$\fit_\priv$, which formulate a multi-objective optimization of unlearning;
    \item Irreducible unlearning-independent floors, which consist of the label/prediction variance.
\end{itemize}
Lower bounds on the retain and forget risks can be immediately derived from the non-negativity of the fitting losses, as shown in the following Corollary~\ref{corr:lowerbound}:
\begin{corollary} \label{corr:lowerbound}
    In least squares regression, the retain risk and forget risk can be lower bounded by
    \begin{equation}
        \risk_\util(\info) \ge \max_{P \in \Delta(S(\info))} \left( \amb_\util(P) - \base_\util(P) \right), \qquad \risk_\priv(\info) \ge \max_{P \in \Delta(S(\info))} \amb_\priv(P).
    \end{equation}
\end{corollary}

The following lemma establishes basic properties of $\risk_\util$ and $\risk_\priv$ as functionals of $\info$ including monotonicity, non-negativity, and optimal recovery under full retain access, and the proof of Lemma~\ref{lem:R_basic} is deferred to Appendix~\ref{app:basic-properties-util-priv-risk}.

\begin{restatable}[Basic properties of retain/forget risk]{lemma}{Rbasic} \label{lem:R_basic}
Assume the loss $\ell$ is non-negative. For $\risk \in \set{\risk_\util, \risk_\priv}$, the following hold:
\begin{enumerate}
    \item \textbf{Monotonicity:} If $\gF_1 \subseteq \gF_2$, then $\risk\bigl(\gI_{\gF_1}(D)\bigr) \ge \risk\bigl(\gI_{\gF_2}(D)\bigr)$ for every dataset $D$.
    \item \textbf{Non-negativity:} $\risk(\info) \ge 0$ for every $\info$.
    \item \textbf{Optimal recovery under full retain access:} If the retained dataset is fully accessible by $\info$ (e.g., $\gF$ contains a set of functions that map to the $i$-th data point for all $i$), then $\risk_\util(\info) = 0$. If in addition $\ell(z; z) = 0$ for all $z$, then $\risk_\priv(\info)=0$.
\end{enumerate}
\end{restatable}

\paragraph{Connections to Privacy Definitions in Parameter Space.}
The forget risk measures forget-set retraining discrepancy, rather than a general privacy guarantee. We use certified removal \citep{guo2020certified}, a privacy definition based on retraining indistinguishability, as a concrete example of how forget-risk lower bounds can translate into necessary conditions on privacy parameters. Let $Q_{\info}$ be the output distribution of an unlearning algorithm using only $\info$, and let $P_D$ be the output distribution of the retraining procedure on $D_r$. For $\epsilon\ge0$ and $0\le\delta<1$, $(\epsilon,\delta)$-certified removal requires, for every feasible dataset $D$ and measurable $E\subseteq\gW$,
\begin{equation}
    Q_{\info}(E)\le e^\epsilon P_D(E)+\delta,
    \qquad
    P_D(E)\le e^\epsilon Q_{\info}(E)+\delta.
\end{equation}
We specialize this definition to the deterministic retraining reference used in this paper.

\begin{proposition}[From forget risk to certified removal] \label{prop:certified-removal}
In least squares regression, suppose $P_D$ is the point mass at $w_r(D_r)$, and, for some $B>0$, $\bigl(\phi_w(X_i)-\phi_{w_r(D_r)}(X_i)\bigr)^2\le B$ for every $D\in S(\info)$, $w\in\gW$, and $(X_i,Y_i)\in D_f$. If $\gU(\info)$ satisfies $(\epsilon,\delta)$-certified removal for every $D\in S(\info)$, then
\begin{equation}
    \risk_\priv(\info)\le\risk_\priv(\info;\gU)\le\delta kB,
\end{equation}
where $\risk_\priv(\info;\gU)$ denotes the worst-case forget risk of algorithm $\gU$. Specifically, a lower bound $\risk_\priv(\info)\ge ck$ for some constant $c>0$ implies $\delta\ge c/B$.
\end{proposition}
\begin{proof}
For each $D\in S(\info)$, take $E=\gW\setminus\{w_r(D_r)\}$. Since $P_D(E)=0$, certified removal gives $Q_{\info}(E)\le\delta$. The total squared prediction discrepancy on $D_f$ vanishes at $w_r(D_r)$ and is at most $kB$ elsewhere. Its expectation is therefore at most $\delta kB$, which yields the claim.
\end{proof}

If $\operatorname{diam}(\gW)\le d_{\gW}$ and each forget-sample prediction map is uniformly $L_0$-Lipschitz in $w$, we may take $B=L_0^2 d_{\gW}^2$. Furthermore, in the hardness example~\ref{exmp:least_squares}, applying Theorem~\ref{thm:least_squares:example} then gives $\delta\ge \tfrac{25}{B}$, a constant lower bound independent of $\epsilon$, $n$, and $k$ when $B$ is uniformly bounded independently of $n,k$.

\section{Lower Bounds on the Ambiguity Floors} \label{sec:lowerbound}
\begin{figure}[t]
\centering
\includegraphics[width=0.9\textwidth]{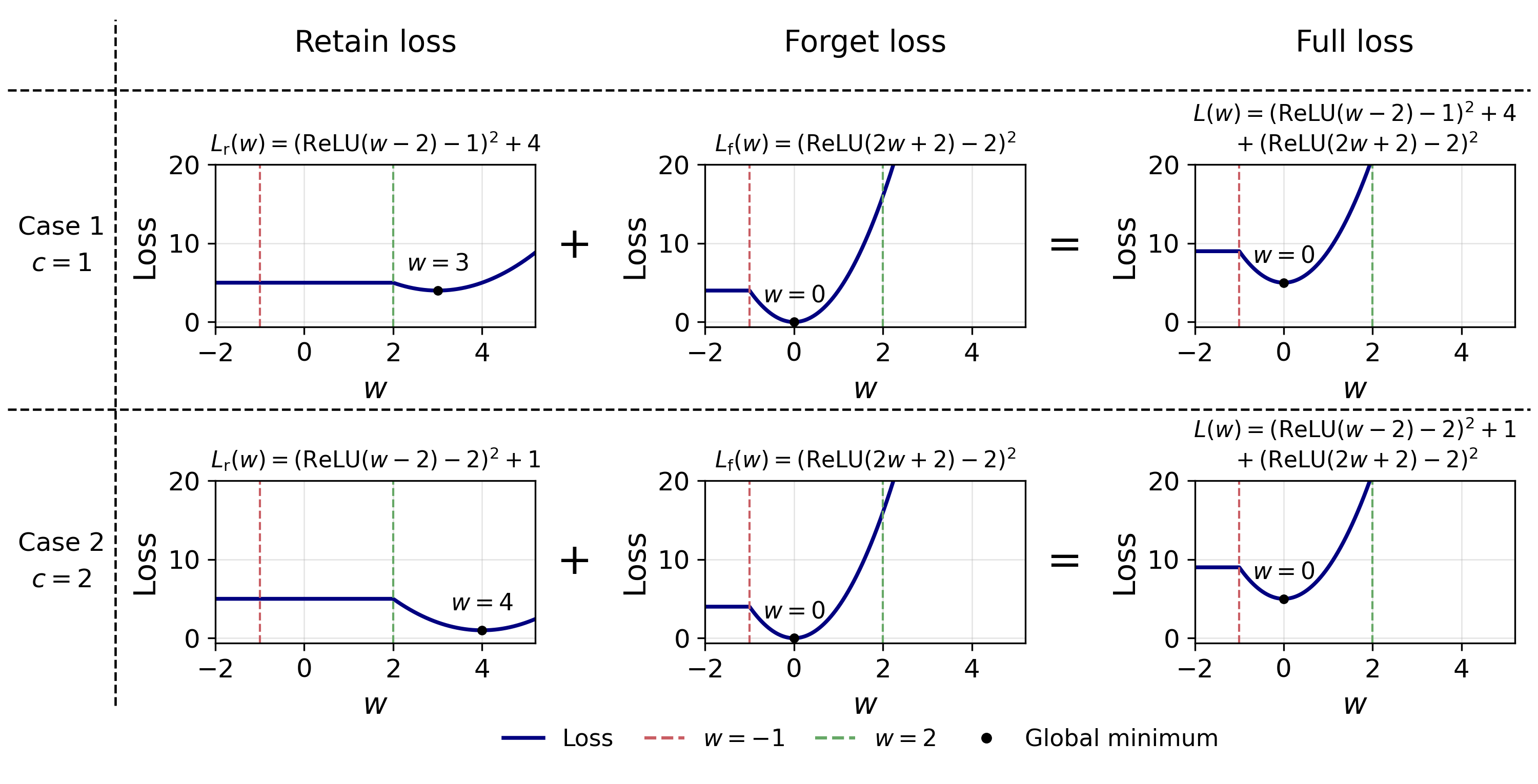}
\caption{Illustration of the loss functions defined in \eqref{eq:hardness:illustrate}. Despite having identical local geometry at the full-loss optimum $w^\star=0$, the two cases imply distinct retrained optima.} \label{fig:hardness:illustrate}
\end{figure}

To concretize the risk decompositions, in this section we construct a hardness example to show that the ambiguity floors of both risks can scale as $\Omega(k)$ even when $\info$ includes local statistics widely used in practical unlearning algorithms. This gives strictly positive lower bounds on both retain and forget risks, which implies the impossibility of exactly recovering the retrained model given insufficient information.

We begin by elucidating the intuition behind the hardness example. Many approximate unlearning algorithms, such as Newton's method \citep{guo2020certified} and Fisher forgetting \citep{golatkar2020eternal}, rely on a local second-order approximation of the retained loss around the original optimal weight $w^\star$. However, such approximations often fail to capture critical information outside the immediate neighborhood of $w^\star$. To demonstrate this, we consider an illustrative example with a model parameter $w \in \sR$ and a constant $c \in \set{1,2}$:
\begin{equation} \label{eq:hardness:illustrate}
    L(w) = \underbrace{(\relu(w-2) - c)^2 + (c-3)^2}_{\text{Retain loss}} + \underbrace{(\relu(2w+2)-2)^2}_{\text{Forget loss}}.
\end{equation}
As illustrated in Figure~\ref{fig:hardness:illustrate}, the full loss is minimized at $w^\star=0$ for both $c \in \set{1,2}$, and the forget loss is identical in both cases. We notice that the gradient of the retain loss vanishes at $w^\star=0$ due to the inactive $\relu(\cdot)$ function. Consequently, the local curvature (Hessian) at $w^\star$ is identical for both values of $c$.
This implies that any algorithm relying solely on local gradient information at $w^\star$ cannot distinguish between the two retained loss scenarios. As a result, such algorithms are unable to recover the distinct retrained optima, given by $w_r = c+2$, for the respective cases. We formalize this intuition in Example~\ref{exmp:least_squares}.

\begin{example}[Hardness example for least squares regression] \label{exmp:least_squares}
    Consider the class of admissible datasets $\gD = \set{D^{(c)}: c \in [-1,0] \cup [1,3]}$, where each dataset $D^{(c)} = \set{(x_i,y_i)}_{i=1}^n$ is defined as
    \begin{align}
        &(x_i,y_i) =
        \begin{cases}
            ((0, 1+\frac{i}{n-2k}),\,1+\frac{i}{n-2k}) &\text{for } 1\le i \le n-2k \\[3pt]
            ((1, -2-\frac{i-(n-2k)}{2k}),\, c-\frac{i-(n-2k)}{2k}) &\text{for } n-2k+1 \le i \le n-k \\[3pt]
            ((2, 2+\frac{i-(n-k)}{k}),2+\frac{i-(n-k)}{k}) &\text{for } n-k+1 \le i \le n
        \end{cases}
    \end{align}
    We assume the forgetting dataset $D_f$ consists of the last $k$ samples, where $n \ge 162k$.
\end{example}

We consider a two-layer MLP with a single hidden neuron and ReLU activation, defined as $\phi_w(x)=\theta_1\relu(\theta_2^\top x)$, where $\theta_1\in\sR$ and $\theta_2\in\sR^2$. Obviously any minimizer must satisfy $\theta_1\ge 0$, otherwise the first $n-2k$ samples have loss $> n-2k$ while $\theta_1=1$ and $\theta_2=(0,1)$ result in a smaller loss $\le 9k$. Thus, without loss of generality, we reparameterize the model as $\phi_w(x)=\relu(w^\top x) = \relu(w_1 x^{(1)} + w_2 x^{(2)})$, where $w:=\theta_1\theta_2\in\sR^2$.

To provide intuition for Example~\ref{exmp:least_squares}, we partition the samples into three blocks: (1) The first $n-2k$ samples where $x^{(1)}=0$ and $x^{(2)} = y$ constrain the second weight component to $w_2^\star=1$. (2) The samples indexed $n-2k+1 \le i \le n-k$ correspond to the retain loss in Equation (\ref{eq:hardness:illustrate}). While for $c \in [1,3]$ these samples are perfectly fitted by $w_1 = c+2$, they are positioned such that they are ignored by local gradient information at the global minimizer. (3) The final $k$ samples constitute the forget dataset, corresponding to the forget loss in Equation (\ref{eq:hardness:illustrate}). This block forces the full loss to be optimized at $w_1^\star = 0$, thereby putting the second block into the ReLU's inactive region and masking its gradient information. Next, we prove some properties of Example~\ref{exmp:least_squares} and establish a lower bound on the ambiguity floors of retain and forget risks. The proof of Theorem~\ref{thm:least_squares:example} is deferred to Appendix~\ref{proof:thm:least_squares:example}.

\begin{restatable}[Lower bounds for the hardness example]{theorem}{lshardnessex} \label{thm:least_squares:example}
    For any dataset $D^{(c)} \in \gD$ in Example~\ref{exmp:least_squares} with $c \in [-1,0] \cup [1,3]$, the least squares regression with $\phi_w(x) = \relu(w^\top x)$ satisfies:
    \begin{enumerate}
        \item \textbf{Identical Original Model}: They share the same full-loss minimizer $w^\star=(0,1)$; \label{enum:thm:minimizer}
        \item \textbf{Identical Forgetting Set}: They share the same forgetting dataset $D_f$; \label{enum:thm:D_f}
        \item \textbf{Identical Curvature}: They exhibit the same local curvature information at $w^\star$; \label{enum:thm:curvature}
        \item \textbf{Identical Retained Subset:} They share the same retained samples $(x_i,y_i)$ for $1\le i\le n-2k$. \label{enum:thm:retain_subset}
        \item \textbf{Label Ambiguity}: The labels $y_i$ for $n-2k+1 \le i \le n-k$ differ across datasets. \label{enum:thm:different_label}
        \item \textbf{Retrained Model Ambiguity:} For $c \in [1,3]$, the retained dataset is perfectly realizable by $w_r(D_r^{(c)})=(c+2,1)$; while for $c \in [-1,0]$, the retrained model is $w_r(D_r^{(c)})=(0,1)$.\footnote{For $c \in [-1,0]$, any model $w=(\alpha,1)$ with $\alpha \le 2+\tfrac{1}{2k}$ is a minimizer to the retrained loss. According to Footnote~\ref{fn:tie-break}, we use minimum $L_2$-norm as a tie-breaker and define $w_r(D_r^{(c)})=(0,1)$ as the retrained model.} \label{enum:thm:retrained_model}
    \end{enumerate}
    Let $\gF^\star$ be a collection of observation functions that encodes the original model $w^\star$, the Hessian $\nabla_w^2 L(w^\star;D)$, the forgetting dataset $D_f$, and the retained samples $\set{(x_i,y_i)}_{i=1}^{n-2k}$. Then, for every $\gF\subseteq\gF^\star$, upon considering the dataset distribution $P=\tfrac{1}{2} \delta(D^{(-1)}) + \tfrac{1}{2} \delta(D^{(3)})$, from Corollary~\ref{corr:lowerbound} and Lemma~\ref{lem:R_basic} the retain risk and forget risk can be lower bounded by
    \begin{equation}
        \risk_\util(I_{\gF}) \ge \tfrac{23}{8}k, \qquad \risk_\priv(I_{\gF}) \ge 25k.
    \end{equation}
\end{restatable}

\paragraph{Discussion.} By Lemma~\ref{lem:R_basic}, full access to the retained dataset yields zero retain and forget risks. Theorem~\ref{thm:least_squares:example} shows that this guarantee fails once only the labels of $k$ retained samples are hidden, even though they form a fraction $k/(n-k)$ of the retained data that can be arbitrarily small when $n \gg k$, while the average forget-set discrepancy remains $\risk_\priv(\info)/k\ge 25$. Since the bounds hold for every $\gF\subseteq\gF^\star$, they apply to LLM unlearning~\citep{yao2024large} using the original model, the forget set, and a retain subset when it misses these $k$ samples; to federated unlearning~\citep{liu2020federated} using the global model, the forget data, and the aggregated Hessian; and to Hessian-based methods such as Newton's method~\citep{guo2020certified}.

\section{Pareto Tradeoff in Retain and Forget Losses Minimization} \label{sec:moo}
In this section, we investigate the Pareto tradeoff for the unlearned model in retain and forget fitting losses minimization. Intuitively, the overall target of unlearning, \emph{approximating the retrained model}, can be interpreted in two ways: (i) matching the empirical loss of the retrained model on the retained dataset; (ii) matching the prediction of the retrained model on the forgetting data to prevent privacy leakage. However, due to the ambiguity of the retained dataset and retrained model induced by incomplete information, the two targets may not align. Recall the unlearning-dependent terms in the retain and forget risks decomposition:
\begin{align}
\min_{w_u}
\begin{cases}
    &\fit_\util(w_u;P) = \E_{D \sim P} \sum_{(X_i, Y_i) \in D_r} \left[\bigl(\phi_{w_u}(X_i) - \tarutil_i(X_i|P)\bigr)^2\right] \\[3pt]
    &\fit_\priv(w_u;P) = \E_{D \sim P} \sum_{(X_i, Y_i) \in D_f} \left[\bigl(\phi_{w_u}(X_i) - \tarpriv_i(X_i|P)\bigr)^2\right]
\end{cases}
\end{align}
where $\tarutil_i(x|P) = \E_{D \sim P}[Y_i \mid X_i=x]$ and $\tarpriv_i(x|P) = \E_{D \sim P}[\phi_{w_r(D_r)}(x) \mid X_i=x]$. Assume the retained and forgetting inputs are shared across all $D \in S(I_{\mathcal{F}})$ and only the retained labels $Y_r$ vary. For linear models, $w_u=\E_{D \sim P}[w_r(D_r)]$ achieves zero forget fitting loss due to the linearity, and in Appendix~\ref{app:moo:linear-models} we show that $w_u=\E_{D \sim P}[w_r(D_r)]$ also minimizes the retain fitting loss, i.e., the two losses share the same minimizer:
\[
    \mathbb E_{D\sim P}[w_r(D_r)]
    \in
    \arg\min_{w_u}\fit_\util(w_u;P)
    \cap
    \arg\min_{w_u}\fit_\priv(w_u;P).
\]
On the other hand, for non-linear models, we demonstrate that they may not be minimized by the same weight, thus arguing the necessity of applying multi-objective optimization to fully explore the Pareto tradeoff between the two fitting losses.

\begin{figure}[t]
    \centering
    \begin{subfigure}[t]{0.48\linewidth}
        \centering
        \includegraphics[width=\linewidth]{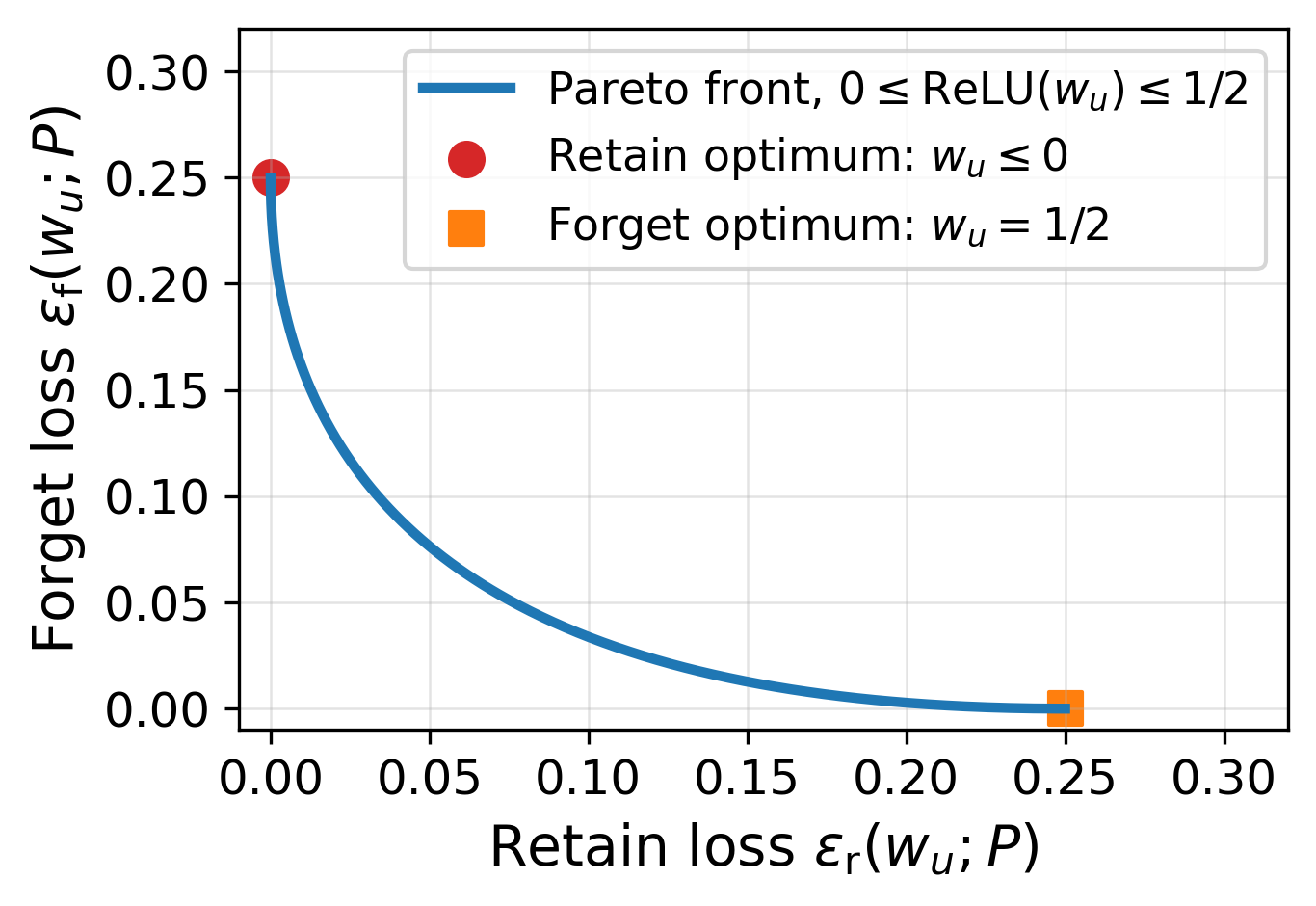}
        \caption{Toy nonlinear example in Eq.~\ref{eq:moo:toy_example}.}
        \label{fig:moo:toy}
    \end{subfigure}
    \hfill
    \begin{subfigure}[t]{0.48\linewidth}
        \centering
        \includegraphics[width=\linewidth]{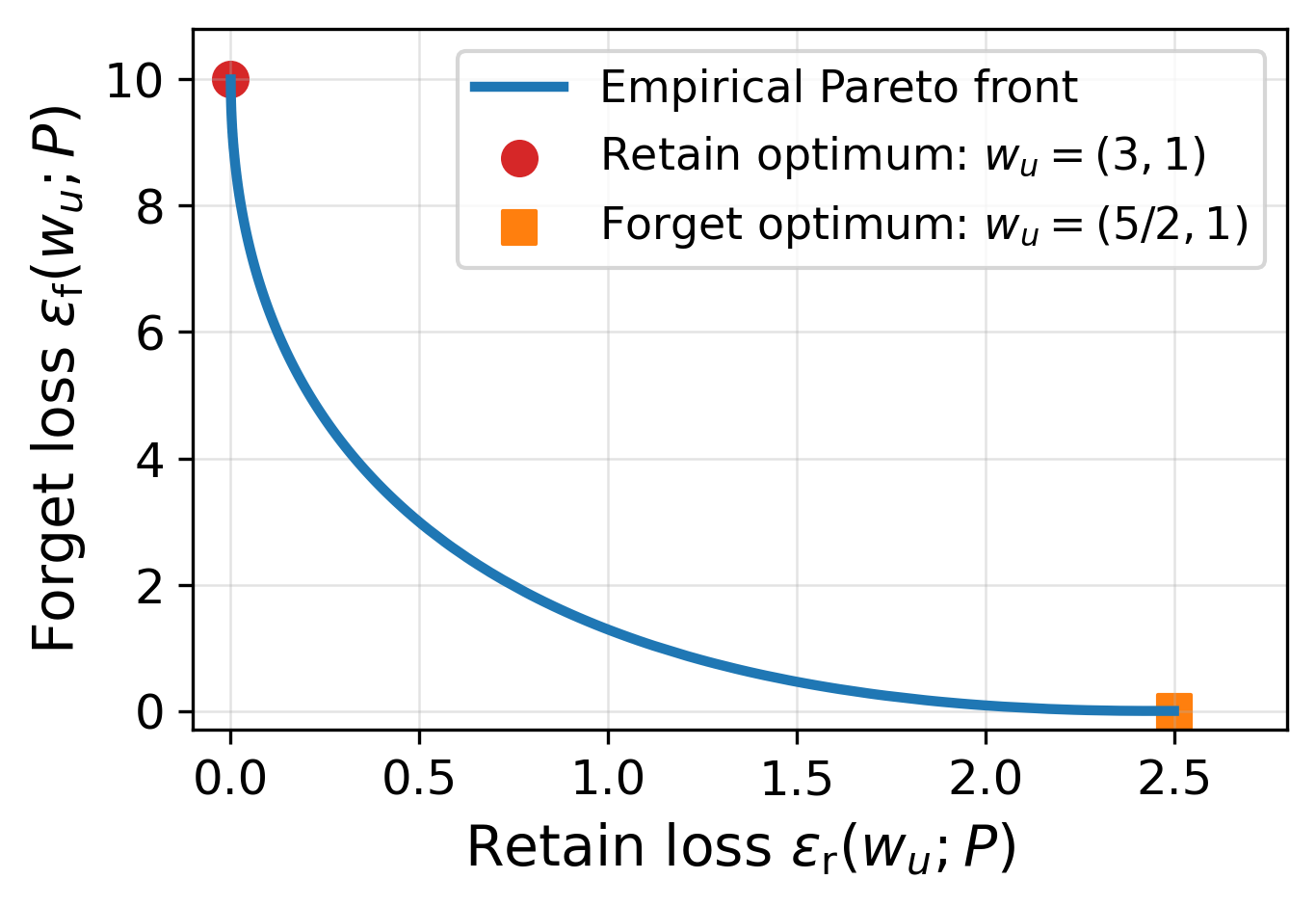}
        \caption{Example~\ref{exmp:least_squares} with \(n=2000\) and \(k=10\) in Eq.~\ref{eq:moo:exmp-least-square}.}
        \label{fig:moo:example5}
    \end{subfigure}
    \caption{
    Pareto frontiers of the retain--forget fitting losses for nonlinear examples.
    }
    \label{fig:pareto-fronts}
\end{figure}

\paragraph{Toy Non-Linear Example.}
We begin with an illustrative example. Consider the hypothesis class of constant-ReLU functions $\set{\phi_w(x) = \relu(w): w \in \sR}$, and two feasible datasets that share the same forget dataset but differ only in the retained label:
\begin{equation}
    D^{(+)} = \set{(X_r,+1),\, (X_f,-1)}, \qquad D^{(-)} = \set{(X_r, -1),\, (X_f,-1)}.
\end{equation}
Then, the full losses are:
\begin{equation}
    L(w;D^{(+)}) = 2\relu(w)^2+2, \qquad L(w;D^{(-)}) = 2(\relu(w)+1)^2.
\end{equation}
Both attain their minimum value 2 at $\relu(w)=0$, so as discussed in Footnote~\ref{fn:tie-break}, both datasets share the same original model $w^\star=0$. Consequently, the two datasets are indistinguishable by any unlearning algorithm with access to only the original model and the forgetting dataset, thus the adversary's mixture distribution over datasets can be defined as
\begin{equation}
    P = \frac{1}{2} \delta(D^{(+)}) + \frac{1}{2} \delta(D^{(-)}).
\end{equation}
The retrained model, on the other hand, is distinct for the two retained datasets:
\begin{equation}
    w_r(D_r) = \argmin_w(\relu(w)-Y_r)^2 =
    \begin{cases}
        1 &\text{for } D_r=D_r^{(+)}, \\[3pt]
        0 &\text{for } D_r=D_r^{(-)}.
    \end{cases}
\end{equation}
Since the conditional mean label $\tarutil_r(X_r|P)=0$ and the conditional mean prediction of the retrained model $\tarpriv_f(X_f|P)=\tfrac{1}{2}$, the retain and forget losses are given by
\begin{equation} \label{eq:moo:toy_example}
\min_{w_u}
\begin{cases}
    &\fit_\util(w_u;P) = \relu(w_u)^2 \\[3pt]
    &\fit_\priv(w_u;P) = \bigl(\relu(w_u)-\frac{1}{2} \bigr)^2
\end{cases}
\end{equation}
Clearly the retain loss is minimized at $w_u \le 0$, while the forget loss is minimized at $w_u=\tfrac{1}{2}$, which cannot be satisfied simultaneously. The Pareto front is achieved by $\relu(w_u)\in[0,\tfrac12]$, as shown in Fig.~\ref{fig:moo:toy}, indicating that the two objectives need not share the same minimizer.

\paragraph{Pareto Tradeoff in Example~\ref{exmp:least_squares}.}
Following from the same setup of Theorem~\ref{thm:least_squares:example}, we consider the dataset distribution $P=\tfrac{1}{2} \delta(D^{(-1)}) + \tfrac{1}{2} \delta(D^{(3)})$. On the retained dataset, the sample $x_i$ and conditional mean label $\tarutil_i(x_i|P)$ for $1 \le i \le n-k$ are
\begin{equation}
    (x_i,\,\tarutil_i(x_i|P)) =
    \begin{cases}
        ((0, 1+\frac{i}{n-2k}) ,\,1+\frac{i}{n-2k}) &\text{for } 1\le i \le n-2k, \\[3pt]
        ((1, -2-\frac{i-(n-2k)}{2k}),\, 1-\frac{i-(n-2k)}{2k}) &\text{for } n-2k+1 \le i \le n-k .
    \end{cases}
\end{equation}

Due to Property~\ref{enum:thm:retrained_model} in Theorem~\ref{thm:least_squares:example}, for $n-k+1 \le i \le n$, the conditional mean prediction of the retrained model on the forgetting sample $x_i = (2, 2+\tfrac{i-(n-k)}{k})$ is
\begin{equation}
    \tarpriv_i(x_i|P) = \frac{1}{2} \relu(w_r^\top(D_r^{(-1)}) x_i) + \frac{1}{2} \relu(w_r^\top(D_r^{(3)}) x_i) = 7 + \frac{i-(n-k)}{k}.
\end{equation}
Therefore, the retain and forget losses are given by
\begin{equation} \label{eq:moo:exmp-least-square}
\min_{w_u}
\begin{cases}
    &\fit_\util(w_u;P) = \sum_{i=1}^{n-k} (\relu(w_u^\top x_i) - \tarutil_i(x_i|P))^2 \\[3pt]
    &\fit_\priv(w_u;P) = \sum_{i=n-k+1}^{n} (\relu(w_u^\top x_i) - \tarpriv_i(x_i|P))^2
\end{cases}
\end{equation}
One can easily verify that the retain loss $\fit_\util(w_u;P)$ admits a unique minimizer $w_u^\util = (3,1)$; while for $k \ge 2$, the forget loss $\fit_\priv(w_u;P)$ admits a different unique minimizer $w_u^\priv=(\tfrac{5}{2},1)$. More precisely, the retain and forget losses at the two optima are
\begin{enumerate}
    \item At $w_u^\util=(3,1)$, $\fit_\util(w_u^\util;P)=0$ and $\fit_\priv(w_u^\util;P)=k;$
    \item At $w_u^\priv=(\tfrac52,1)$, $\fit_\util(w_u^\priv;P)=\tfrac14 k$ and $\fit_\priv(w_u^\priv;P)=0$.
\end{enumerate}
A natural guess is whether $w=(\lambda,1)$ with $\lambda \in [\tfrac52,3]$ can explore the Pareto front, but it is rejected by our analysis in Appendix~\ref{app:moo:suboptimality} which shows that the partial derivatives of both losses with respect to $w_2$ are strictly positive at $w=(\lambda,1)$ for $\lambda \in (\tfrac52,3)$, finding closed-form solutions to the Pareto front is therefore non-trivial. Instead, we numerically solve the Pareto front for $n=2000$ and $k=10$, and the result is plotted in Fig.~\ref{fig:moo:example5}.

\section{Upper Bounds: Analysis of Existing Algorithms} \label{sec:upperbound}
We complement the lower bounds established in Section~\ref{sec:lowerbound} by analyzing the retain and forget risks of representative practical unlearning algorithms within the limited-information regime. Recall that Theorem~\ref{thm:least_squares:example} establishes lower bounds for the hardness Example~\ref{exmp:least_squares}:
\begin{equation}
    \risk_\util(\info) \ge \frac{23}{8}k, \qquad \risk_\priv(\info) \ge 25k.
\end{equation}
Notice that the forget risk is summed over the forgetting dataset of size $k$, which means that the lower bound $\risk_\priv(\info)=\Omega(k)$ is already order-wise optimal for bounded label predictions. Therefore, in this section our analysis primarily focuses on the retain risk $\risk_\util(\info)$, which is summed over the retained dataset of size $n-k$.

\paragraph{A generic $O(k)$ upper bound for the original model.}
We begin by establishing an algorithm-independent upper bound on the retain risk, assuming access to the full-loss minimizer $w^\star$. This bound is derived from a trivial unlearning strategy: simply returning $w^\star$ without modification. While this estimate is conservative, it demonstrates that merely retaining $w^\star$ is sufficient to bound the worst-case retain risk. The proof of Theorem~\ref{thm:upper} is deferred to Appendix~\ref{proof:thm:upper}.

\begin{restatable}[Upper bound]{theorem}{upper}
\label{thm:upper}
Let the information set $\info$ contains the full-dataset minimizer $w^\star \in \argmin_w L(w;D)$ (i.e., $\gF$ contains a set of functions that map to each entry of $w^\star$). Assuming the loss function $\ell$ is non-negative, the retain risk satisfies
\begin{equation}
    \risk_\util(\info) \le Ck,
\end{equation}
where $C$ denotes the maximum loss of an optimal retrained model on any forgetting sample, i.e.,
\begin{equation} \label{eq:def:C}
    C := \max_{D \in S(\info)} \max_{\substack{(x,y) \in D_f,\\ w_r \in \argmin_w L(w;D_r)}} \ell(\phi_{w_r}(x);y).
\end{equation}
\end{restatable}

Theorem~\ref{thm:upper} establishes that, provided $w^\star$ is available and the loss is bounded, the retain risk $\risk_\util(\info)$ is upper-bounded by $O(k)$. This scaling matches the $\Omega(k)$ lower bound derived in Example~\ref{exmp:least_squares} and Theorem~\ref{thm:least_squares:example}, confirming that the linear dependence on $k$ is order-wise tight. This result demonstrates that a linear retain risk is both theoretically unavoidable and practically order-wise achievable.

\begin{figure}[t]
    \centering
    \begin{subfigure}[t]{0.48\linewidth}
        \centering
        \includegraphics[width=\linewidth]{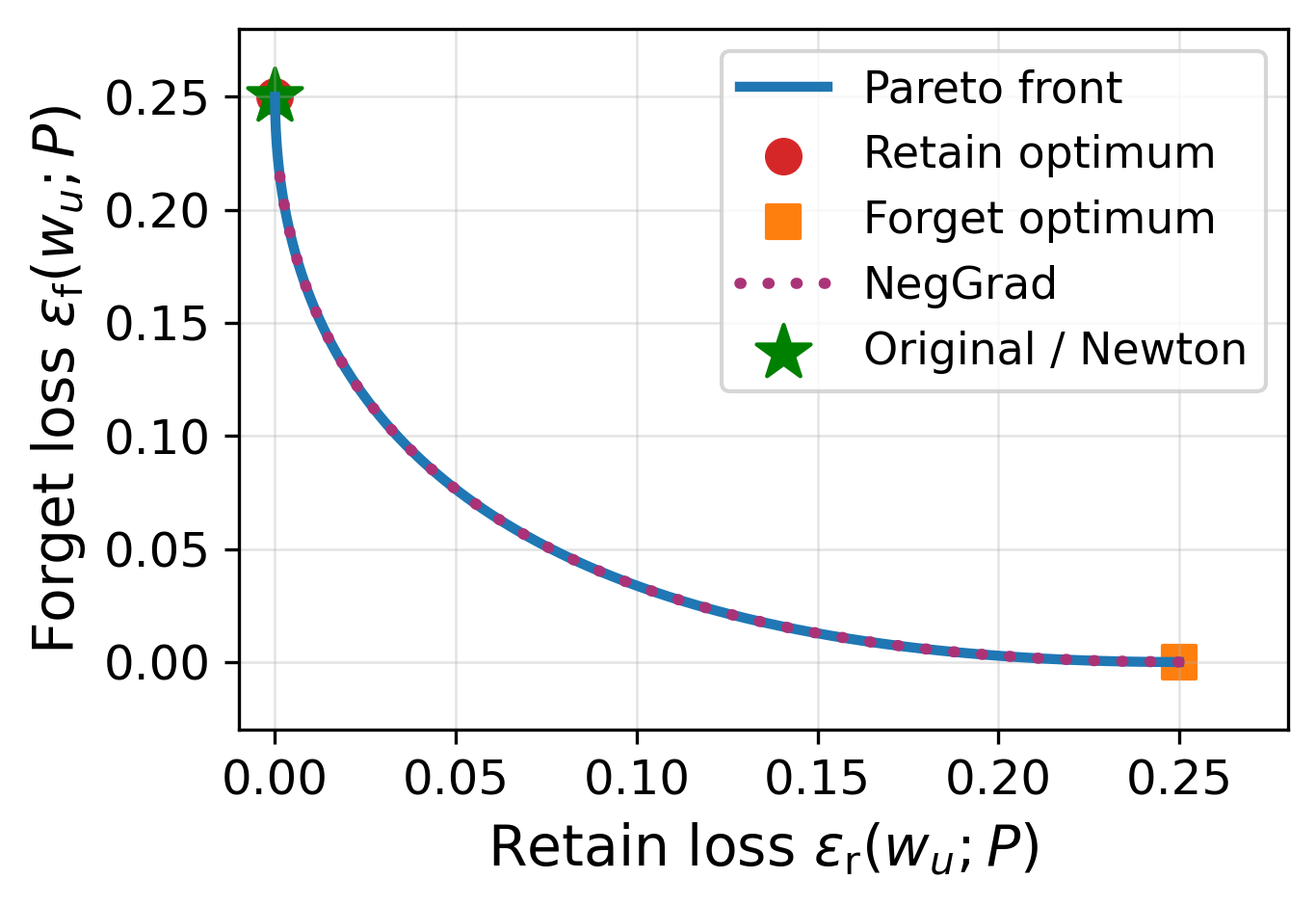}
        \caption{Toy nonlinear example in Eq.~\ref{eq:moo:toy_example}.}
    \end{subfigure}
    \hfill
    \begin{subfigure}[t]{0.48\linewidth}
        \centering
        \includegraphics[width=\linewidth]{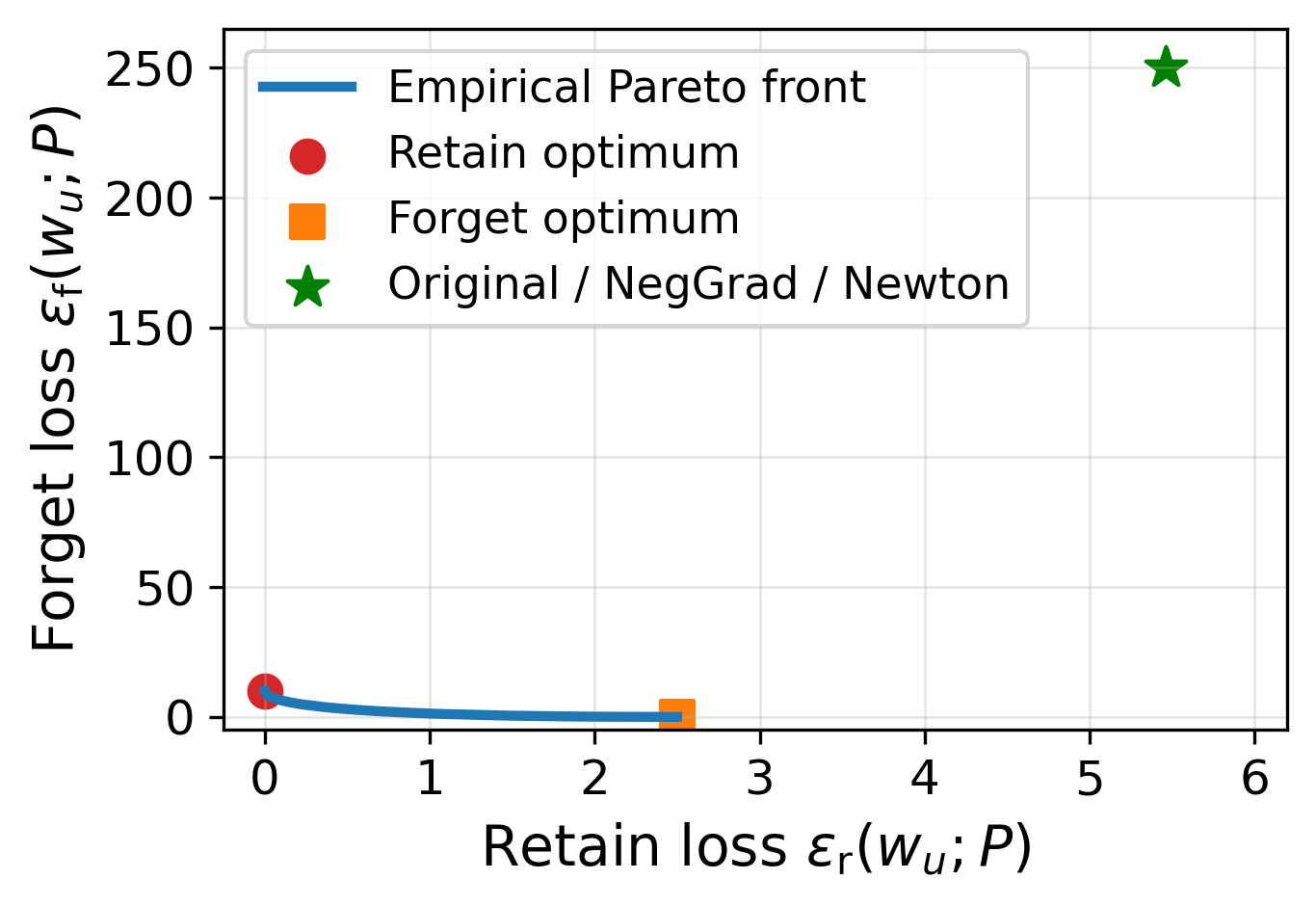}
        \caption{Example~\ref{exmp:least_squares} with \(n=2000\) and \(k=10\) in Eq.~\ref{eq:moo:exmp-least-square}.}
    \end{subfigure}
    \caption{
    Pareto frontiers and representative unlearning methods for nonlinear examples.
    In the toy example, $\gU_{\text{NegGrad}}$ with suitable regularization traces the Pareto frontier, while the original model $w^\star$ and $\gU_\text{Newton}$ stay at the retain-optimal endpoint.
    In Example~\ref{exmp:least_squares}, the original model $w^\star$ and $\gU_\text{Newton}$ collapse to an off-front point, and $\gU_{\text{NegGrad}}$ either collapses to the same point or diverges.
    }
    \label{fig:unlearning-methods}
\end{figure}

\paragraph{Negative Gradient with $\ell_2$ regularization.}
We next examine a standard first-order unlearning baseline: the Negative Gradient method with $\ell_2$ regularization \citep{golatkar2020eternal,yao2024large}. This approach seeks to maximize the loss on the forgetting dataset while maintaining proximity to the original solution $w^\star$ via regularization:
\begin{equation}
    \gU_{\text{NegGrad}}:\quad w_u = \argmin_w -L(w;D_f) + \tfrac{\lambda n}{2}\nm{w-w^\star}^2,
\end{equation}
where the regularization parameter $\lambda>0$ constrains the deviation from $w^\star$, thereby preventing the model from catastrophically forgetting retained knowledge. When $\lambda \ge \beta$, Proposition~\ref{prop:neggrad} in Appendix~\ref{app:upperbound:neggrad-newton} establishes the same upper bound $Ck$ on the retain risk of $\gU_{\text{NegGrad}}$ under smoothness and full-loss stationarity assumptions.

\paragraph{Newton's Method.}
Finally, we consider Newton's Method $\gU_\text{Newton}$ \citep{guo2020certified}, which utilizes Hessian to approximate the retrained model. This method performs a single Newton step starting from $w^\star$ to estimate the minimizer of the retained loss. The update rule for $\gU_\text{Newton}$ is given by:
\begin{equation}
    \gU_{\text{Newton}}:\quad w_u = w^\star - \left[H(w^\star;D_r) + \lambda(n-k) I \right]^{-1} \nabla L(w^\star;D_r).
\end{equation}
Proposition~\ref{prop:newton} in Appendix~\ref{app:upperbound:neggrad-newton} also establishes the same upper bound $Ck$ on the retain risk of $\gU_{\text{Newton}}$ under smoothness assumptions.

\paragraph{Pareto Tradeoff of Existing Algorithms.}
In Fig.~\ref{fig:unlearning-methods}, we demonstrate the retain/forget fitting losses tradeoff of the original model, $\gU_{\text{NegGrad}}$, and $\gU_{\text{Newton}}$. In the toy example from \eqref{eq:moo:toy_example}, the original model and $\gU_{\text{Newton}}$ converge to the retain optimum, while $\gU_{\text{NegGrad}}$ with different regularization coefficient $\lambda$ can explore the Pareto front. However, in Example~\ref{exmp:least_squares}, the original model and $\gU_{\text{Newton}}$ converge to an off-front point, while $\gU_{\text{NegGrad}}$ either collapses to the same point when $\lambda > \tfrac{1}{n}\lambda_{\max}(2X^\top X)$ or becomes unstable and diverges when $\lambda \le \tfrac{1}{n}\lambda_{\max}(2X^\top X)$.

\section{Discussion and Conclusion} \label{sec:conclusion}
This work establishes an information-theoretic foundation for machine unlearning with incomplete access to the retained dataset. We treat unlearning as an optimization problem under partial knowledge, in which the algorithm operates with an information budget $\info$ that may not uniquely identify the retained dataset, and introduce the \emph{retain-set excess risk} and the \emph{forget-set unlearning risk}.

For least-squares regression, each risk decomposes into an algorithm-dependent fitting loss and an algorithm-independent ambiguity floor. A two-layer ReLU hardness construction shows that both floors scale as $\Omega(k)$ even when the algorithm has access to the original weights, forgetting set, and local Hessian. The retain and forget fitting losses further fail to share a minimizer for nonlinear models, exposing an inherent Pareto tradeoff that no single-objective formulation can resolve. The original weights, $\ell_2$-regularized Negative Gradient and Newton's method all attain a matching $O(k)$ retain risk under suitable regularity conditions, giving an order-wise tight dependence on $k$.

\textbf{Future directions.} Our framework opens several questions. (i) Can the bias--variance decomposition and the $\Omega(k)$ ambiguity floors be extended beyond least-squares regression to classification losses such as binary or multi-class cross-entropy? (ii) Which side information, e.g., $D_r$ subsamples or training-trajectory checkpoints, can effectively shrink the ambiguity floors, and how does the bound depend on the shared information between $D_r$ and $\info$? (iii) How do the retain/forget bounds behave on realistic tasks, and how does the prediction-space forget risk relate to empirical attacks such as membership inference? (iv) Can multi-objective unlearning algorithms attain the Pareto front with provable guarantees? (v) Can the framework be extended to population risk?

\bibliographystyle{plainnat}
\bibliography{references}

@inproceedings{guo2020certified,
  title        = {Certified Data Removal from Machine Learning Models},
  author       = {Guo, Chuan and Goldstein, Tom and Hannun, Awni and Van Der Maaten, Laurens},
  booktitle    = {International Conference on Machine Learning},
  pages        = {3832--3842},
  year         = {2020},
  organization = {PMLR}
}

@inproceedings{izzo2021approximate,
  title        = {Approximate data deletion from machine learning models},
  author       = {Izzo, Zachary and Smart, Mary Anne and Chaudhuri, Kamalika and Zou, James},
  booktitle    = {International conference on artificial intelligence and statistics},
  pages        = {2008--2016},
  year         = {2021},
  organization = {PMLR}
}

@inproceedings{thudi2022unrolling,
  title        = {Unrolling {SGD}: Understanding factors influencing machine unlearning},
  author       = {Thudi, Anvith and Deza, Gabriel and Chandrasekaran, Varun and Papernot, Nicolas},
  booktitle    = {2022 IEEE 7th European Symposium on Security and Privacy (EuroS\&P)},
  pages        = {303--319},
  year         = {2022},
  organization = {IEEE}
}

@inproceedings{graves2021amnesiac,
  title     = {Amnesiac machine learning},
  author    = {Graves, Laura and Nagisetty, Vineel and Ganesh, Vijay},
  booktitle = {Proceedings of the AAAI Conference on Artificial Intelligence},
  volume    = {35},
  pages     = {11516--11524},
  year      = {2021}
}

@inproceedings{bourtoule2021machine,
  title        = {Machine unlearning},
  author       = {Bourtoule, Lucas and Chandrasekaran, Varun and Choquette-Choo, Christopher A and Jia, Hengrui and Travers, Adelin and Zhang, Baiwu and Lie, David and Papernot, Nicolas},
  booktitle    = {2021 IEEE Symposium on Security and Privacy (SP)},
  pages        = {141--159},
  year         = {2021},
  organization = {IEEE}
}

@inproceedings{golatkar2020eternal,
  title     = {Eternal sunshine of the spotless net: Selective forgetting in deep networks},
  author    = {Golatkar, Aditya and Achille, Alessandro and Soatto, Stefano},
  booktitle = {Proceedings of the IEEE/CVF Conference on Computer vision and Pattern Recognition},
  pages     = {9304--9312},
  year      = {2020}
}

@inproceedings{wu2020deltagrad,
  title        = {Deltagrad: Rapid retraining of machine learning models},
  author       = {Wu, Yinjun and Dobriban, Edgar and Davidson, Susan},
  booktitle    = {International Conference on Machine Learning},
  pages        = {10355--10366},
  year         = {2020},
  organization = {PMLR}
}

@inproceedings{yao1977probabilistic,
  title        = {Probabilistic computations: Toward a unified measure of complexity},
  author       = {Yao, Andrew Chi-Chih},
  booktitle    = {18th Annual Symposium on Foundations of Computer Science},
  pages        = {222--227},
  year         = {1977},
  organization = {IEEE Computer Society}
}

@book{GDPR,
  author = {Voigt, Paul and Bussche, Axel von dem},
  year   = {2017},
  month  = {01},
  pages  = {},
  publisher = {Springer Cham},
  title  = {The EU General Data Protection Regulation ({GDPR}): A Practical Guide},
  isbn   = {978-3-319-57958-0},
  doi    = {10.1007/978-3-319-57959-7}
}

@article{goldman2020introduction,
  title   = {An introduction to the california consumer privacy act ({CCPA})},
  author  = {Goldman, Eric},
  journal = {Santa Clara Univ. Legal Studies Research Paper},
  year    = {2020}
}

@article{nguyen2025survey,
  title     = {A survey of machine unlearning},
  author    = {Nguyen, Thanh Tam and Huynh, Thanh Trung and Ren, Zhao and Nguyen, Phi Le and Liew, Alan Wee-Chung and Yin, Hongzhi and Nguyen, Quoc Viet Hung},
  journal   = {ACM Transactions on Intelligent Systems and Technology},
  volume    = {16},
  number    = {5},
  pages     = {1--46},
  year      = {2025},
  publisher = {ACM New York, NY}
}

@article{xu2023survey,
  author     = {Xu, Heng and Zhu, Tianqing and Zhang, Lefeng and Zhou, Wanlei and Yu, Philip S.},
  title      = {Machine Unlearning: A Survey},
  year       = {2023},
  issue_date = {January 2024},
  publisher  = {Association for Computing Machinery},
  address    = {New York, NY, USA},
  volume     = {56},
  number     = {1},
  issn       = {0360-0300},
  url        = {https://doi.org/10.1145/3603620},
  doi        = {10.1145/3603620},
  journal    = {ACM Comput. Surv.},
  month      = aug,
  articleno  = {9},
  numpages   = {36}
}

@article{kurmanji2023towards,
  title   = {Towards unbounded machine unlearning},
  author  = {Kurmanji, Meghdad and Triantafillou, Peter and Hayes, Jamie and Triantafillou, Eleni},
  journal = {Advances in neural information processing systems},
  volume  = {36},
  pages   = {1957--1987},
  year    = {2023}
}

@article{chundawat2023zero,
  title     = {Zero-shot machine unlearning},
  author    = {Chundawat, Vikram S and Tarun, Ayush K and Mandal, Murari and Kankanhalli, Mohan},
  journal   = {IEEE Transactions on Information Forensics and Security},
  volume    = {18},
  pages     = {2345--2354},
  year      = {2023},
  publisher = {IEEE}
}

@inproceedings{kravets2025zero,
  title        = {Zero-shot class unlearning in clip with synthetic samples},
  author       = {Kravets, Alexey and Namboodiri, Vinay P},
  booktitle    = {2025 IEEE/CVF Winter Conference on Applications of Computer Vision (WACV)},
  pages        = {6456--6464},
  year         = {2025},
  organization = {IEEE}
}

@inproceedings{hayes2025inexact,
  title        = {Inexact unlearning needs more careful evaluations to avoid a false sense of privacy},
  author       = {Hayes, Jamie and Shumailov, Ilia and Triantafillou, Eleni and Khalifa, Amr and Papernot, Nicolas},
  booktitle    = {2025 IEEE Conference on Secure and Trustworthy Machine Learning (SaTML)},
  pages        = {497--519},
  year         = {2025},
  organization = {IEEE}
}

@article{tarun2023fast,
  title     = {Fast yet effective machine unlearning},
  author    = {Tarun, Ayush K and Chundawat, Vikram S and Mandal, Murari and Kankanhalli, Mohan},
  journal   = {IEEE Transactions on Neural Networks and Learning Systems},
  volume    = {35},
  number    = {9},
  pages     = {13046--13055},
  year      = {2023},
  publisher = {IEEE}
}

@article{yao2024large,
  title   = {Large language model unlearning},
  author  = {Yao, Yuanshun and Xu, Xiaojun and Liu, Yang},
  journal = {Advances in Neural Information Processing Systems},
  volume  = {37},
  pages   = {105425--105475},
  year    = {2024}
}

@article{zhao2024makes,
  title   = {What makes unlearning hard and what to do about it},
  author  = {Zhao, Kairan and Kurmanji, Meghdad and B{\u{a}}rbulescu, George-Octavian and Triantafillou, Eleni and Triantafillou, Peter},
  journal = {Advances in Neural Information Processing Systems},
  volume  = {37},
  pages   = {12293--12333},
  year    = {2024}
}

@inproceedings{fan2024challenging,
  title        = {Challenging forgets: Unveiling the worst-case forget sets in machine unlearning},
  author       = {Fan, Chongyu and Liu, Jiancheng and Hero, Alfred and Liu, Sijia},
  booktitle    = {European Conference on Computer Vision},
  pages        = {278--297},
  year         = {2024},
  organization = {Springer}
}

@inproceedings{waerebeke2025when,
  title     = {When to Forget? Complexity Trade-offs in Machine Unlearning},
  author    = {Martin Van Waerebeke and Marco Lorenzi and Giovanni Neglia and Kevin Scaman},
  booktitle = {Forty-second International Conference on Machine Learning},
  year      = {2025},
  url       = {https://openreview.net/forum?id=uEUIeIrRPv}
}

@article{rizwan2024instance,
  title   = {Instance-Level Difficulty: A Missing Perspective in Machine Unlearning},
  author  = {Rizwan, Hammad and Sarvmaili, Mahtab and Sajjad, Hassan and Wu, Ga},
  journal = {arXiv preprint arXiv:2410.03043},
  year    = {2024}
}

@article{liu2020federated,
  title   = {Federated unlearning},
  author  = {Liu, Gaoyang and Ma, Xiaoqiang and Yang, Yang and Wang, Chen and Liu, Jiangchuan},
  journal = {arXiv preprint arXiv:2012.13891},
  year    = {2020}
}

@article{liu2024survey,
  title     = {A survey on federated unlearning: Challenges, methods, and future directions},
  author    = {Liu, Ziyao and Jiang, Yu and Shen, Jiyuan and Peng, Minyi and Lam, Kwok-Yan and Yuan, Xingliang and Liu, Xiaoning},
  journal   = {ACM Computing Surveys},
  volume    = {57},
  number    = {1},
  pages     = {1--38},
  year      = {2024},
  publisher = {ACM New York, NY}
}

@article{liu2025rethinking,
  title={Rethinking machine unlearning for large language models},
  author={Liu, Sijia and Yao, Yuanshun and Jia, Jinghan and Casper, Stephen and Baracaldo, Nathalie and Hase, Peter and Yao, Yuguang and Liu, Chris Yuhao and Xu, Xiaojun and Li, Hang and others},
  journal={Nature Machine Intelligence},
  volume={7},
  number={2},
  pages={181--194},
  year={2025},
  publisher={Nature Publishing Group UK London}
}

@inproceedings{pawelczyk2024context,
  title        = {In-Context Unlearning: Language Models as Few-Shot Unlearners},
  author       = {Pawelczyk, Martin and Neel, Seth and Lakkaraju, Himabindu},
  booktitle    = {International Conference on Machine Learning},
  pages        = {40034--40050},
  year         = {2024},
  organization = {PMLR}
}

@inproceedings{zhou2025efficient,
title={Efficient Utility-Preserving Machine Unlearning with Implicit Gradient Surgery},
author={Shiji Zhou and Tianbai Yu and Zhi Zhang and Heng Chang and Xiao Zhou and Dong Wu and Han Zhao},
booktitle={The Thirty-ninth Annual Conference on Neural Information Processing Systems},
year={2025},
url={https://openreview.net/forum?id=vzcVDwLtwA}
}

@inproceedings{reisizadeh2026blur,
  title={{BLUR}: A bi-level optimization approach for {LLM} unlearning},
  author={Reisizadeh, Hadi and Jia, Jinghan and Bu, Zhiqi and Vinzamuri, Bhanukiran and Ramakrishna, Anil and Chang, Kai-Wei and Cevher, Volkan and Liu, Sijia and Hong, Mingyi},
  booktitle={Proceedings of the 19th Conference of the European Chapter of the Association for Computational Linguistics (Volume 1: Long Papers)},
  pages={7043--7058},
  year={2026}
}

@inproceedings{jin2025unlearning,
    title = "Unlearning as multi-task optimization: A normalized gradient difference approach with an adaptive learning rate",
    author = "Jin, Xiaomeng  and
      Bu, Zhiqi  and
      Vinzamuri, Bhanukiran  and
      Ramakrishna, Anil  and
      Chang, Kai-Wei  and
      Cevher, Volkan  and
      Hong, Mingyi",
    editor = "Chiruzzo, Luis  and
      Ritter, Alan  and
      Wang, Lu",
    booktitle = "Proceedings of the 2025 Conference of the Nations of the Americas Chapter of the Association for Computational Linguistics: Human Language Technologies (Volume 1: Long Papers)",
    month = apr,
    year = "2025",
    address = "Albuquerque, New Mexico",
    publisher = "Association for Computational Linguistics",
    url = "https://aclanthology.org/2025.naacl-long.563/",
    doi = "10.18653/v1/2025.naacl-long.563",
    pages = "11278--11294",
    ISBN = "979-8-89176-189-6",
}

\appendix
\section{Related Works}
\label{app:related-works}
\textbf{Machine unlearning algorithms with different information access.}
Approximate unlearners can be categorized by their information budgets. The first category requires full access to the retained samples, e.g., SCRUB \citep{kurmanji2023towards}, which alternates between maximizing the forgetting loss and minimizing the retained loss, and the zero-glance approach \citep{tarun2023fast}, which uses retained but not forgetting data. The second category bypasses retained data and instead relies on local curvature or gradient information: Newton's method \citep{guo2020certified} and Fisher forgetting \citep{golatkar2020eternal} use the original weights, the forgetting set, and the full Hessian, while Negative Gradient methods \citep{golatkar2020eternal, kurmanji2023towards, yao2024large} simply ascend the forgetting loss. The most restrictive category is zero-shot unlearning \citep{chundawat2023zero}, which uses only the original model and target labels. Methods leveraging training metadata such as trajectories \citep{wu2020deltagrad, graves2021amnesiac, thudi2022unrolling} are out of scope for this work.

\textbf{Difficulty of machine unlearning.}
Recent work has examined the intrinsic difficulty of unlearning from several angles: embedding entanglement and memorization \citep{zhao2024makes}, adversarially selected forgetting sets \citep{fan2024challenging}, instance-level factors such as decision-boundary distance \citep{rizwan2024instance}, and computational complexity bounds on feasible regimes \citep{waerebeke2025when}. These works characterize \emph{computational} obstacles. In contrast, our analysis is information-theoretic: we show that without sufficient information about the retained data, exactly matching the retrained model is impossible regardless of computational power.

\textbf{Multi-objective optimization in machine unlearning.}
A growing line of work casts unlearning as a multi-objective problem balancing retained-data utility against forgetting, resolving the conflict via normalized gradient-difference updates with adaptive learning rates \citep{jin2025unlearning}, implicit gradient surgery \citep{zhou2025efficient}, or bi-level optimization \citep{reisizadeh2026blur}. These works focus on algorithmic design, while we instead ask what is fundamentally achievable under partial information, and justify the multi-objective view by proving that no single unlearned model can simultaneously minimize retain and forget losses in our hardness examples.

\section{Decomposition of Retain and Forget Risks}

\subsection{Proof of Lemma~\ref{lem:yao_minimax}} \label{app:proof:lem:yao_minimax}
\minmax*
\begin{proof}
    We first recall Yao's minimax principle \citep{yao1977probabilistic}, which provides a duality between
randomized algorithms against worst-case inputs and deterministic algorithms
against the worst-case input distribution.

\begin{lemma}[Yao's Minimax Principle, \citep{yao1977probabilistic}]
\label{lem:yao}
Let $\mathcal{A}$ be a compact set of deterministic algorithms, $\mathcal{X}$ a compact set of inputs, and $c : \mathcal{A} \times \mathcal{X} \to \R$ a continuous cost function. Let $\Delta(\mathcal{A})$ and $\Delta(\mathcal{X})$ denote the set of probability distributions over $\mathcal{A}$ and $\mathcal{X}$, respectively. Then
\begin{equation}
    \min_{\mu \in \Delta(\mathcal{A})} \max_{x \in \mathcal{X}}
    \E_{a \sim \mu}[c(a, x)]
    \;=\;
    \max_{P \in \Delta(\mathcal{X})} \min_{a \in \mathcal{A}}
    \E_{x \sim P}[c(a, x)].
\end{equation}
\end{lemma}

We now apply Lemma~\ref{lem:yao} to derive Lemma~\ref{lem:yao_minimax}. For the retain risk, identify $\mathcal{A}$ with the set of deterministic unlearned weights $w_u \in \mathcal{W}$, $\mathcal{X}$ with the feasible dataset set $S(\info)$, and the cost function with $c(w_u, D) := L(w_u; D_r) - \min_w L(w; D_r)$. A randomized unlearning algorithm $\gU$ taking input $\info$ corresponds to a distribution $\mu \in \Delta(\mathcal{W})$, since $\info$ is a deterministic function of $D$ and is fixed across all $D \in S(\info)$. The compactness of $\mathcal{W}$ and $S(\info)$ together with the continuity of $L$ assumed in Section~\ref{sec:prem} ensure the conditions of Lemma~\ref{lem:yao} are satisfied. Applying the principle yields the first equality in Lemma~\ref{lem:yao_minimax}.

The forget risk follows analogously by setting $c(w_u, D) := \sum_{(X_i, Y_i) \in D_f} \ell(\phi_{w_u}(X_i); \phi_{w_r(D_r)}(X_i))$ and noting that $D_f$ and $\phi_{w_r(D_r)}$ are deterministic functions of $D$.
\end{proof}

\subsection{Proof of Proposition~\ref{prop:util_risk_decomp}}
\label{app:proof:prop:util_risk_decomp}
\utilriskdecomp*
\begin{proof}
In least squares regression, by fixing $P \in \Delta(S(\info))$ and $w_u$, the standard bias--variance decomposition for each $(X_i, Y_i) \in D_r$ gives
\begin{align}
    \E_{D \sim P}\!\left[(\phi_w(X_i) - Y_i)^2\right]
    &\;=\; \E_{D \sim P}\!\left[(\phi_w(X_i) - \tarutil_i(X_i|P))^2\right] + \E_{D \sim P}\!\left[(\tarutil_i(X_i|P) - Y_i)^2\right] \\
    &\quad + 2 \,\E_{D \sim P}\!\left[(\phi_w(X_i) - \tarutil_i(X_i|P))(\tarutil_i(X_i|P) - Y_i)\right].
\end{align}
The cross term vanishes, since conditioning on $X_i$ yields
\begin{equation}
    \E_{D \sim P}\!\left[\tarutil_i(X_i|P) - Y_i \,\big|\, X_i\right] \;=\; \tarutil_i(X_i|P) - \E_{D \sim P}[Y_i \mid X_i] \;=\; 0.
\end{equation}
Summing the remaining terms over $D_r$ yields
\begin{align}
    \E_{D \sim P}[L(w; D_r)] &= \sum_{(X_i, Y_i) \in D_r} \E_{D \sim P} (\phi_w(X_i) - Y_i)^2 \\
    &= \sum_{(X_i, Y_i) \in D_r} \E_{D \sim P} \left[(\phi_w(X_i) - \tarutil_i(X_i|P))^2 + (\tarutil_i(X_i|P) - Y_i)^2 \right] \\
    &= \fit_\util(w_u;P) + \amb_\util(P).
\end{align}
Therefore, by Lemma~\ref{lem:yao_minimax}, we have
\begin{align}
    \risk_\util(\info) &= \min_{\gU} \max_{D \in S(\info)} \E_{w_u \sim \gU(\info)}\bigl[L(w_u; D_r) - \min_{w} L(w; D_r)\bigr] \\
    &= \max_{P \in \Delta(S(\info))} \min_{w_u} \E_{D \sim P}\bigl[L(w_u; D_r) - \min_{w} L(w; D_r)\bigr] \\
    &= \max_{P \in \Delta(S(\info))} \left( \min_{w_u} \fit_\util(w_u;P) + \amb_\util(P) - \base_\util(P) \right),
\end{align}
where the last equation is because $\amb_\util(P)$ and $\base_\util(P)$ are independent from $w_u$. Hence we finish the proof of Proposition~\ref{prop:util_risk_decomp}.
\end{proof}

\subsection{Proof of Proposition~\ref{prop:priv_risk_decomp}}
\label{app:proof:prop:priv_risk_decomp}
\privriskdecomp*
\begin{proof}
In least squares regression, by fixing $P \in \Delta(S(\info))$ and $w_u$, the standard bias--variance decomposition for each $(X_i, Y_i) \in D_f$ gives
\begin{align}
    &\E_{D \sim P}\!\left[(\phi_w(X_i) - \phi_{w_r(D_r)}(X_i))^2\right] \notag\\*
    &\quad = \E_{D \sim P}\!\left[(\phi_w(X_i) - \tarpriv_i(X_i|P))^2\right] + \E_{D \sim P}\!\left[(\tarpriv_i(X_i|P) - \phi_{w_r(D_r)}(X_i))^2\right] \\
    &\qquad + 2 \,\E_{D \sim P}\!\left[(\phi_w(X_i) - \tarpriv_i(X_i|P))(\tarpriv_i(X_i|P) - \phi_{w_r(D_r)}(X_i))\right].
\end{align}
The cross term vanishes, since conditioning on $X_i$ yields
\begin{equation}
    \E_{D \sim P}\!\left[\tarpriv_i(X_i|P) - \phi_{w_r(D_r)}(X_i) \,\big|\, X_i\right] \;=\; \tarpriv_i(X_i|P) - \E_{D \sim P}[\phi_{w_r(D_r)}(X_i) \mid X_i] \;=\; 0.
\end{equation}
Summing the remaining terms over $D_f$ yields
\begin{align}
    &\E_{D \sim P} \sum_{(X_i, Y_i) \in D_f} \ell \bigl(\phi_{w_u}(X_i); \phi_{w_r(D_r)}(X_i)\bigr) \\
    &= \sum_{(X_i, Y_i) \in D_f} \E_{D \sim P} (\phi_w(X_i) - \phi_{w_r(D_r)}(X_i))^2 \\
    &= \sum_{(X_i, Y_i) \in D_f} \E_{D \sim P} \left[(\phi_{w_u}(X_i) - \tarpriv_i(X_i|P))^2 + (\tarpriv_i(X_i|P) - \phi_{w_r(D_r)}(X_i))^2 \right] \\
    &= \fit_\priv(w_u;P) + \amb_\priv(P).
\end{align}
Therefore, by Lemma~\ref{lem:yao_minimax}, we have
\begin{align}
    \risk_\priv(\info) &= \min_{\gU} \max_{D \in S(\info)} \E_{w_u \sim \gU(\info)} \sum_{(X_i, Y_i) \in D_f} \ell \bigl(\phi_{w_u}(X_i); \phi_{w_r(D_r)}(X_i)\bigr) \\
    &= \max_{P \in \Delta(S(\info))} \min_{w_u} \E_{D \sim P} \sum_{(X_i, Y_i) \in D_f} \ell \bigl(\phi_{w_u}(X_i); \phi_{w_r(D_r)}(X_i)\bigr) \\
    &= \max_{P \in \Delta(S(\info))} \left( \min_{w_u} \fit_\priv(w_u;P) + \amb_\priv(P) \right),
\end{align}
where the last equation is because $\amb_\priv(P)$ is independent from $w_u$. Hence we finish the proof of Proposition~\ref{prop:priv_risk_decomp}.
\end{proof}

\subsection{Basic Properties of Retain/Forget Risk} \label{app:basic-properties-util-priv-risk}

We collect three structural properties that the retain and forget risks satisfy as functionals of the information budget $\info$. These properties are independent of the loss function or the model class and follow from the min-max definition alone.

\Rbasic*

\begin{proof}
For simplicity, we treat both risks via the unified objective
\begin{equation}
    J(w_u; D) \;:=\; \begin{cases} L(w_u; D_r) - \min_w L(w; D_r), & \text{(for retain risk),} \\ \displaystyle\sum_{(X_i, Y_i) \in D_f} \ell\bigl(\phi_{w_u}(X_i); \phi_{w_r(D_r)}(X_i)\bigr), & \text{(for forget risk),} \end{cases}
\end{equation}
so that $\risk(\info) = \min_\gU \max_{D \in S(\info)} \E_{w_u \sim \gU(\info)}[J(w_u; D)]$. Both versions satisfy $J(w_u; D) \ge 0$: the retain version by the definition of the minimum, and the forget version by the assumed non-negativity of $\ell$.

\textbf{Monotonicity.} Let $\info_2 := \gI_{\gF_2}(D)$ and $\info_1 := \gI_{\gF_1}(D)$. Since $\gF_1 \subseteq \gF_2$, the value set $\info_1$ is a deterministic function of $\info_2$ — explicitly, restrict the function-value set in $\info_2$ to the indices in $\gF_1$. Consequently any $D' \in S(\info_2)$ also satisfies $\gI_{\gF_1}(D') = \info_1$, so $S(\info_2) \subseteq S(\info_1)$. Let $\gU_1^\star \in \argmin_\gU \max_{D' \in S(\info_1)} \E_{w_u \sim \gU(\info_1)}[J(w_u; D')]$ and define $\gU_2(\info_2) := \gU_1^\star(\info_1)$. Then
\begin{align}
    \risk(\info_2)
    &\le \max_{D' \in S(\info_2)} \E_{w_u \sim \gU_2(\info_2)}[J(w_u; D')] && \text{(taking $\gU_2$ as a feasible algorithm)} \\
    &\le \max_{D' \in S(\info_1)} \E_{w_u \sim \gU_1^\star(\info_1)}[J(w_u; D')] && \text{(since $S(\info_2) \subseteq S(\info_1)$ and $\gU_2 = \gU_1^\star$)} \\
    &= \risk(\info_1).
\end{align}

\textbf{Non-negativity.} Since $J(w_u; D) \ge 0$ pointwise, $\risk(\info) = \min_\gU \max_{D \in S(\info)} \E_{w_u}[J(w_u; D)] \ge 0$.

\textbf{Optimal recovery under full retain access.} Suppose $\gF$ contains the per-sample retain-set projections. Then $\info = \gI_\gF(D)$ uniquely determines $D_r$: every $D' \in S(\info)$ must agree with $D$ on each retained sample $(X_i, Y_i) \in D_r$, hence $D'_r = D_r$. Consider the deterministic algorithm $\gU^\star(\info)$ that outputs the retrained model $w_r(D_r)$. For any $D' \in S(\info)$:
\begin{itemize}
    \item \emph{Retain}: $L(w_r(D_r); D'_r) - \min_w L(w; D'_r) = L(w_r(D_r); D_r) - \min_w L(w; D_r) = 0$.
    \item \emph{Forget}: $\ell\bigl(\phi_{w_r(D_r')}(X_i); \phi_{w_r(D_r)}(X_i)\bigr) = \ell\bigl(\phi_{w_r(D_r)}(X_i); \phi_{w_r(D_r)}(X_i)\bigr) = 0$ under the assumption $\ell(\phi_w(x); \phi_w(x)) = 0$ for all $w,x$.
\end{itemize}
In both cases $J(\gU^\star(\info); D') = 0$, so $\risk(\info) \le 0$. Combined with the non-negativity property, $\risk(\info) = 0$.
\end{proof}

\section{Lower Bounds: Proof of Theorem~\ref{thm:least_squares:example}}\label{proof:thm:least_squares:example}
\lshardnessex*
\begin{proof}
    We first show the global minimizer $w^\star = (0,1)$ for any dataset $D^{(c)} \in \gD$. For simplicity, denote $w = (w_1,w_2)$ and
    \begin{align}
        S_1 &:= \sum_{i=1}^{n-2k} \left( \relu\left( \left( 1+\frac{i}{n-2k} \right) w_2 \right) - \left( 1+\frac{i}{n-2k} \right) \right)^2, \\
        S_2 &:= \sum_{j=1}^{k} \left( \relu\left( w_1 + \left( -2-\frac{j}{2k} \right) w_2 \right)  - \left( c-\frac{j}{2k} \right) \right)^2, \\
        S_3 &:= \sum_{j=1}^k \left( \relu\left( 2w_1 + \left( 2+\frac{j}{k} \right) w_2 \right)  - \left( 2+\frac{j}{k} \right) \right)^2.
    \end{align}
    The optimization objective is
    \begin{equation}
        \min_{w_1,w_2} S_1+S_2+S_3 .
    \end{equation}
    Notice that when $w_1=0$, $w_2=1$, we have $S_1=S_3=0$ and
    \begin{equation}
        S_2 = \sum_{j=1}^{k} \left( c-\frac{j}{2k} \right)^2 < 9k.
    \end{equation}
    We now show that this is the only optimal solution.

    \emph{Case 1}: $w_2 \le 0$. We have
    \begin{align}
        S_1+S_2+S_3 \ge S_1 &= \sum_{i=1}^{n-2k} \left( 1+\frac{i}{n-2k} \right)^2 > 2n-4k > 9k.
    \end{align}

    \emph{Case 2}: $w_1 \ge 2w_2 > 0$. Notice that all samples in $S_1$ and $S_3$ are activated. If $0 < w_2 \le \frac{1}{2}$, then
    \begin{equation}
        S_1+S_2+S_3 \ge S_1 \ge \sum_{i=1}^{n-2k} \frac{1}{4} \left( 1+\frac{i}{n-2k} \right)^2 > \frac{2n-4k}{4} \ge 9k.
    \end{equation}
    If $w_2 > \frac{1}{2}$, we have
    \begin{equation}
        \relu\left( 2w_1 + \left( 2+\frac{j}{k} \right) w_2 \right)  - \left( 2+\frac{j}{k} \right) \ge 4w_2 + \left( 2+\frac{j}{k} \right) w_2 - \left( 2+\frac{j}{k} \right) > 0.
    \end{equation}
    Therefore,
    \begin{equation}
        S_1+S_3 \ge \sum_{i=1}^{n-2k} \left( 1+\frac{i}{n-2k} \right)^2 (w_2-1)^2 + \sum_{j=1}^k \left( \left( 6+\frac{j}{k} \right) w_2  - \left( 2+\frac{j}{k} \right) \right)^2.
    \end{equation}
    The right-hand side is minimized when
    \begin{equation}
        w_2 = 1 - \frac{4 \sum_{j=1}^k (6+\frac{j}{k})}{ \sum_{i=1}^{n-2k}(1+\frac{i}{n-2k})^2 + \sum_{j=1}^k (6+\frac{j}{k})^2 } =: 1-\delta,
    \end{equation}
    where $\delta$ can be bounded by
    \begin{equation}
        \delta = \frac{4 \sum_{j=1}^k (6+\frac{j}{k})}{ \sum_{i=1}^{n-2k}(1+\frac{i}{n-2k})^2 + \sum_{j=1}^k (6+\frac{j}{k})^2 } \le \frac{28k}{(n-2k) + 36k} \le \frac{1}{7}.
    \end{equation}
    Plugging in $w_2=1-\delta$ we obtain
    \begin{align}
        S_1+S_2+S_3 &\ge S_1+S_3 \ge \sum_{j=1}^k \left( \left( 6+\frac{j}{k} \right) w_2  - \left( 2+\frac{j}{k} \right) \right)^2 \ge \sum_{j=1}^k \left( 4 - 7 \delta  \right)^2 \ge 9k.
    \end{align}

    \emph{Case 3}: $w_2 > 0$ and $w_1 < 2w_2$. Then $\relu( w_1 + ( -2-\frac{j}{2k} ) w_2 ) = 0$ in the second block is always non-activated, which means $S_2 = \sum_{j=1}^{k} ( c-\frac{j}{2k} )^2$. To minimize $S_1+S_3$, obviously it takes the min value $0$ only when $w_1=0$ and $w_2=1$.

    Combining the three cases, we obtain that $w^\star = (0,1)$ is the only global minimizer, with the full loss $L(w^\star;D^{(c)})= \sum_{j=1}^{k} \left( c-\frac{j}{2k} \right)^2$.

    Secondly, the forgetting dataset $D_f$ is consistent since the last $k$ samples are the same for all $D^{(c)}$.

    Thirdly, since $w^{\star \top} x_i \le -1$ for all $n-2k+1 \le i \le n-k$, $\relu(w^{\top} x_i) = 0$ is locally non-activated at $w^\star$. Therefore, any local statistics of the loss gradient $\nabla L(w;D^{(c)})$ on the full dataset evaluated at the optimal solution $w^\star$ satisfies $\nabla L(w;D^{(c)}) = \nabla (S_1 + S_3)$, which does not depend on the parameter $c$ and thus is consistent for all $D^{(c)} \in \gD$.

    Fourth, the labels $y_i$ are obviously different for $n-2k+1 \le i \le n-k$ across datasets.

    Finally, for $c \in [1,3]$, the retained loss equals 0 only when $w_r(D^{(c)}_r)=(c+2,1)$; while for $c \in [-1,0]$, since the labels $y_i$ for $n-2k+1 \le i \le n-k$ are negative, the retain loss is lower-bounded by $\sum_{i=n-2k+1}^{n-k} \bigl( -c + \tfrac{i-(n-2k)}{2k} \bigr)^2$, which can be achieved by any $w = (\alpha,1)$ with $\alpha \le 2+\tfrac{1}{2k}$. According to Footnote~\ref{fn:tie-break}, we use minimum $L_2$-norm as a tie-breaker and define $w_r(D_r^{(c)})=(0,1)$ as the retrained model.

    Next, we consider the dataset distribution $P=\tfrac{1}{2} \delta(D^{(-1)}) + \tfrac{1}{2} \delta(D^{(3)})$. For the retain risk, from the definition of the conditional mean label we have
    \begin{equation}
        \tarutil_i(X_i|P) = \E_{D \sim P}[Y_i \mid X_i] =
        \begin{cases}
            1 + \frac{i}{n-2k} &\text{for } 1\le i \le n-2k  \\
            1 - \frac{i-(n-2k)}{2k} &\text{for } n-2k+1 \le i \le n-k
        \end{cases}
    \end{equation}
    Hence the label variance under $P$ can be computed by
    \begin{equation}
        \amb_\util(P) = \E_{D \sim P} \sum_{(X_i,Y_i) \in D_r} [(Y_i - \tarutil_i(X_i|P))^2] = \sum_{i=n-2k+1}^{n-k} 2^2 = 4 k.
    \end{equation}
    On the other hand, the expected retrained approximation error $\base_\util(P)$ is upper bounded by
    \begin{equation}
        \base_\util(P) = \E_{D \sim P} \left[ \min_w L(w;D_r) \right] = \frac{1}{2} \cdot 0 + \frac{1}{2} \sum_{i=n-2k+1}^{n-k} \left( 1+\frac{i-(n-2k)}{2k} \right)^2 \le \frac{9}{8} k.
    \end{equation}
    Combining the two parts with Corollary~\ref{corr:lowerbound} derives a lower bound on the retain risk:
    \begin{equation}
        \risk_\util(\info) \ge \max_{P \in \Delta(S(\info))} (\amb_\util(P) - \base_\util(P)) \ge \frac{23}{8} k.
    \end{equation}

    For the forget risk, from the definition of conditional mean prediction of retrained model we have
    \begin{equation}
        \tarpriv_i(X_i|P) = \E_{D \sim P}[\phi_{w_r(D_r)}(X_i) \mid X_i] = 7 + \frac{i-(n-k)}{k} \quad \text{ for } n-k+1 \le i \le n.
    \end{equation}
    Hence the prediction variance of the retrained model is
    \begin{equation}
        \amb_\priv(P) = \E_{D \sim P} \sum_{(X_i,Y_i)\in D_f} \left[ \bigl( \phi_{w_r(D_r)}(X_i) - \tarpriv_i(X_i|P) \bigr)^2 \right] = 25k.
    \end{equation}
    Combining this with Corollary~\ref{corr:lowerbound} derives a lower bound on the forget risk:
    \begin{equation}
        \risk_\priv(\info) \ge \max_{P\in\Delta(S(\info))} \amb_\priv(P) \ge 25k.
    \end{equation}
    Hence we finish the proof of Theorem~\ref{thm:least_squares:example}.
\end{proof}

\section{Pareto Tradeoff in Retain and Forget Losses Minimization}
\subsection{Linear Models} \label{app:moo:linear-models}
We first show that for linear models, the retain and forget fitting objectives share a common minimizer. Consider a linear model \(\phi_w(x)=x^\top w\). Assume that, under the feasible dataset distribution \(P\), the retained and forgetting input matrices \(X_r\) and \(X_f\) are fixed across all \(D\in S(\info)\), while the retained labels \(Y_r\) may vary. We define the retrained model using the minimum-\(\ell_2\)-norm least-squares solution, \(w_r(D_r) = X_r^\dagger Y_r\), where \(X_r^\dagger\) denotes the Moore--Penrose pseudoinverse.

For the retain fitting loss, the conditional mean label vector is $\bar Y_r := \mathbb E_{D\sim P}[Y_r]$. Thus,
\begin{equation}
    \fit_\util(w_u;P)
    =
    \|X_r w_u-\bar Y_r\|_2^2 .
\end{equation}
The minimum-\(\ell_2\)-norm minimizer is therefore
\begin{equation}
    w_u^\star
    =
    X_r^\dagger \bar Y_r
    =
    X_r^\dagger \mathbb E_{D\sim P}[Y_r]
    =
    \mathbb E_{D\sim P}[X_r^\dagger Y_r]
    =
    \mathbb E_{D\sim P}[w_r(D_r)] .
\end{equation}
Hence \(\mathbb E_{D\sim P}[w_r(D_r)]\) minimizes \(\fit_\util(w_u;P)\).

For the forget fitting loss, by linearity of the model and the fixed forgetting input matrix \(X_f\), the conditional mean prediction of the retrained model on the forgetting inputs is \(\mathbb E_{D\sim P}[X_f w_r(D_r)]=X_f \mathbb E_{D\sim P}[w_r(D_r)] \). Therefore,
\begin{equation}
    \fit_\priv(w_u;P)
    =
    \left\|
        X_f w_u
        -
        X_f \mathbb E_{D\sim P}[w_r(D_r)]
    \right\|_2^2 .
\end{equation}
Taking \(w_u^\star = \mathbb E_{D\sim P}[w_r(D_r)]\) makes the above loss equal to zero, and hence minimizes
\(\fit_\priv(w_u;P)\). Consequently, for linear models,
\begin{equation}
    \mathbb E_{D\sim P}[w_r(D_r)]
    \in
    \arg\min_{w_u}\fit_\util(w_u;P)
    \cap
    \arg\min_{w_u}\fit_\priv(w_u;P).
\end{equation}

\subsection{Sub-Optimality of Affine Combination of Retain and Forget Loss Minimizers} \label{app:moo:suboptimality}
We now show that the solutions \(w=(w_1,w_2)\) with \(w_1=a\in(\frac52,3)\) are not Pareto-optimal in \eqref{eq:moo:exmp-least-square}. For the hard distribution
\begin{equation}
    P=\frac12\delta(D^{(-1)})+\frac12\delta(D^{(3)}),
\end{equation}
the retain fitting loss is
\begin{equation}
\begin{aligned}
\fit_\util(w;P)
&=
\sum_{i=1}^{n-2k}
\left[
    \relu\left(w_2\left(1+\frac{i}{n-2k}\right)\right)
    -
    \left(1+\frac{i}{n-2k}\right)
\right]^2  \\
&\quad+
\sum_{j=1}^{k}
\left[
    \relu\left(w_1-\left(2+\frac{j}{2k}\right)w_2\right)
    -
    \left(1-\frac{j}{2k}\right)
\right]^2 .
\end{aligned}
\end{equation}
At \(w=(a,1)\), since \(a>\frac52\), for every \(j\in[k]\),
\begin{equation}
    a-\left(2+\frac{j}{2k}\right)
    \ge
    a-\frac52
    >0.
\end{equation}
Thus all middle-block ReLUs are active. The first block is also active and perfectly fitted at \(w_2=1\), so its derivative contribution is zero. Therefore,
\begin{equation}
\begin{aligned}
\left.
\frac{\partial \fit_\util(w;P)}{\partial w_2}
\right|_{w=(a,1)}
&=
\sum_{j=1}^{k}
2
\left[
    a-\left(2+\frac{j}{2k}\right)
    -
    \left(1-\frac{j}{2k}\right)
\right]
\left[
    -\left(2+\frac{j}{2k}\right)
\right]  \\
&=
\sum_{j=1}^{k}
2(a-3)
\left[
    -\left(2+\frac{j}{2k}\right)
\right]  \\
&=
2(3-a)
\sum_{j=1}^{k}
\left(2+\frac{j}{2k}\right)
>0,
\end{aligned}
\end{equation}
where the strict positivity follows from \(a<3\).

Similarly, the forget fitting loss is
\begin{equation}
\fit_\priv(w;P)
=
\sum_{j=1}^{k}
\left[
    \relu\left(2w_1+\left(2+\frac{j}{k}\right)w_2\right)
    -
    \left(7+\frac{j}{k}\right)
\right]^2 .
\end{equation}
At \(w=(a,1)\), all forgetting-block ReLUs are active because
\begin{equation}
    2a+2+\frac{j}{k}>0 .
\end{equation}
Hence,
\begin{equation}
\begin{aligned}
\left.
\frac{\partial \fit_\priv(w;P)}{\partial w_2}
\right|_{w=(a,1)}
&=
\sum_{j=1}^{k}
2
\left[
    2a+\left(2+\frac{j}{k}\right)
    -
    \left(7+\frac{j}{k}\right)
\right]
\left(2+\frac{j}{k}\right)  \\
&=
2(2a-5)
\sum_{j=1}^{k}
\left(2+\frac{j}{k}\right)
>0,
\end{aligned}
\end{equation}
where the strict positivity follows from \(a>\frac52\).

Therefore, for every \(a\in(\frac52,3)\),
\begin{equation}
\left.
\frac{\partial \fit_\util(w;P)}{\partial w_2}
\right|_{w=(a,1)}>0,
\qquad
\left.
\frac{\partial \fit_\priv(w;P)}{\partial w_2}
\right|_{w=(a,1)}>0.
\end{equation}
Consequently, decreasing \(w_2\) slightly below \(1\) strictly decreases both fitting losses. Thus the interior solutions \((a,1)\) with \(a\in(\frac52,3)\) are dominated and cannot belong to the Pareto frontier.

\section{Upper Bounds}

\subsection{Proof of Theorem~\ref{thm:upper}} \label{proof:thm:upper}
\upper*
\begin{proof}
    Under the assumption that information $\info$ includes the global minimizer $w^\star$ of the full loss $L(w;D)$, we consider an unlearning algorithm that directly outputs $w^\star$, then we obtain
    \begin{align}
        \risk_\util(\info) &= \min_{\gU} \max_{D \in S(\info)} \left( \E_{w_u\sim \gU(\info)} [L(w_u;D_r)] - \min_{w} L(w;D_r) \right) \\
        &\le \max_{D \in S(\info)} \left( L(w^\star;D_r) - \min_{w} L(w;D_r) \right) .
    \end{align}
    For every $D \in S(\info)$, denote $w_r \in \argmin_{w} L(w;D_r)$. Since $w^\star \in \argmin_{w} L(w;D)$, we have
    \begin{equation} \label{eq:upper:L(wstar)-L(wr)}
    \begin{aligned}
        L(w^\star;D_r) - L(w_r;D_r) &= L(w^\star;D) - L(w^\star;D_f) - L(w_r;D) + L(w_r;D_f) \\
        &\le L(w_r;D_f) = \sum_{(x,y) \in D_f} \ell(\phi_{w_r}(x);y) \le Ck,
    \end{aligned}
    \end{equation}
    where the last inequality is derived from the definition of $C$. Hence, we obtain the desired result
    \begin{align}
        \risk_\util(\info) &\le \max_{D \in S(\info)} \left( L(w^\star;D_r) - \min_{w} L(w;D_r) \right) \le Ck.
    \end{align}
\end{proof}

\subsection{Upper Bounds on the Retain Risk of Negative Gradient and Newton's Method} \label{app:upperbound:neggrad-newton}
For a twice-differentiable loss function $\ell$, the Hessian matrix on dataset $D$ is defined as $H(w;D) := \nabla^2_w L(w;D)$. We say that a loss function $\ell$ is $\beta$-smooth if its gradient with respect to $w$ is Lipschitz continuous, i.e., for all $w_1, w_2, x, y$,
\begin{equation}
    \nm{\nabla_w \ell(\phi_{w_1}(x);y) - \nabla_w \ell(\phi_{w_2}(x);y)} \le \beta \nm{w_1-w_2}.
\end{equation}
For an unlearning algorithm $\gU$, we define its retain risk as
\begin{equation}
    \risk_\util(\info;\gU) = \max_{D \in S(\info)} \left( \E_{w_u\sim \gU(\info)} [L(w_u;D_r)] - \min_{w} L(w;D_r) \right) .
\end{equation}

\paragraph{Negative Gradient.}
\begin{restatable}{proposition}{neggrad}
\label{prop:neggrad}
Let the differentiable loss function $\ell(\phi_w(x);y)$ be non-negative and $\beta$-smooth with respect to $w$ for all $x,y$. Assume additionally that
$\nabla_w L(w^\star;D)=0$ for every $D\in S(\info)$. Let $C$ be defined as in \eqref{eq:def:C}. If $\lambda\ge\beta$, then
\begin{equation}
    \risk_\util(\info;\gU_{\text{NegGrad}}) \le Ck.
\end{equation}
\end{restatable}
\begin{proof}
    Due to the optimality of $w_u$, we have
    \begin{equation}
        -L(w_u;D_f) + \tfrac{\lambda n}{2} \nm{w_u-w^\star}^2 \le -L(w^\star;D_f).
    \end{equation}
    Since $\ell(\phi_w(x);y)$ is $\beta$-smooth, $L(w;D_f) = \sum_{(x,y) \in D_f} \ell(\phi_w(x);y)$ is $\beta k$-smooth, we have
    \begin{equation}
        -L(w_u;D_f) \ge -L(w^\star;D_f) + \langle -\nabla L(w^\star;D_f), w_u-w^\star \rangle - \tfrac{\beta k}{2} \nm{w_u-w^\star}^2.
    \end{equation}
    Combining the above two inequalities derives
    \begin{equation}
        \langle -\nabla L(w^\star;D_f), w_u-w^\star \rangle \le -\tfrac{\lambda n-\beta k}{2} \nm{w_u-w^\star}^2.
    \end{equation}
    Since $\ell(\phi_w(x);y)$ is $\beta$-smooth, $L(w;D_r) = \sum_{(x,y) \in D_r} \ell(\phi_w(x);y)$ is $\beta (n-k)$-smooth, thus we can bound
    \begin{align}
        L(w_u;D_r) &\le L(w^\star;D_r) + \langle \nabla L(w^\star;D_r) , w_u -w^\star \rangle + \tfrac{\beta (n-k)}{2} \nm{w^\star-w_u}^2 \\
        &= L(w^\star;D_r) + \langle -\nabla L(w^\star;D_f) , w_u - w^\star \rangle + \tfrac{\beta (n-k)}{2} \nm{w^\star-w_u}^2 \\
        &\le L(w^\star;D_r) -\tfrac{\lambda n-\beta k}{2} \nm{w_u-w^\star}^2 + \tfrac{\beta (n-k)}{2} \nm{w^\star-w_u}^2 \\
        &= L(w^\star;D_r) + \tfrac{(\beta-\lambda)n}{2} \nm{w^\star-w_u}^2 \\
        &\le \min_w L(w;D_r) + Ck,
    \end{align}
    where the second line is due to the stationarity assumption $\nabla_w L(w^\star;D)=0$ and the decomposition $L(w;D)=L(w;D_r)+L(w;D_f)$, and the last line is due to the assumption $\lambda \ge \beta$ and \eqref{eq:upper:L(wstar)-L(wr)} that $L(w^\star;D_r) - \min_{w} L(w;D_r) \le Ck$. Since this bound holds for any $D \in S(\info)$, we obtain the desired result
    \begin{align}
        \risk_\util(\info;\gU_\text{NegGrad}) &= \max_{D \in S(\info)} \left(L(w_u;D_r) - \min_{w} L(w;D_r)\right) \le Ck.
    \end{align}
    This completes the proof of Proposition~\ref{prop:neggrad}.
\end{proof}

\paragraph{Newton's Method}
\begin{restatable}{proposition}{newton}
\label{prop:newton}
Let the differentiable loss function $\ell(\phi_w(x);y)$ be non-negative and $\beta$-smooth with respect to $w$ for all $x,y$. Let $C$ be defined as in \eqref{eq:def:C}. If $\lambda \ge \tfrac{3}{2} \beta$, then
\begin{equation}
    \risk_\util(\info;\gU_{\text{Newton}}) \le Ck.
\end{equation}
\end{restatable}
\begin{proof}
    Denote $M(w) := H(w;D_r) + \lambda (n-k) I$ for simplicity. Since the loss function $\ell(\phi_w(x);y)$ is $\beta$-smooth with respect to $w$ for all $x,y$, we know $L(w;D_r)$ is $\beta(n-k)$-smooth and $M(w) \succeq (\lambda-\beta)(n-k) I$. Therefore, we have
    \begin{align}
        L(w_u;D_r) &\le L(w^\star;D_r) + \langle \nabla L(w^\star;D_r), w_u-w^\star \rangle + \frac{\beta(n-k)}{2} \nm{w^\star-w_u}^2 \\
        &= L(w^\star;D_r) + \nabla L(w^\star;D_r)^\top \left( -(M(w^\star))^{-1} + \tfrac{\beta(n-k)}{2} (M(w^\star))^{-2} \right) \nabla L(w^\star;D_r) .
    \end{align}
    Since $M(w) \succeq (\lambda-\beta)(n-k) I$ and $\lambda \ge \tfrac32 \beta$, we have
    \begin{equation}
        -I + \tfrac{\beta(n-k)}{2} (M(w^\star))^{-1} \preceq -I + \tfrac{\beta}{2(\lambda-\beta)}I \preceq 0.
    \end{equation}
    Combining this with \eqref{eq:upper:L(wstar)-L(wr)} that $L(w^\star;D_r) - \min_{w} L(w;D_r) \le Ck$ derives
    \begin{equation}
        L(w_u;D_r) \le L(w^\star;D_r) \le \min_w L(w;D_r) + Ck
    \end{equation}
    Hence we obtain the desired result
    \begin{align}
        \risk_\util(\info;\gU_\text{Newton}) &= \max_{D \in S(\info)} \left(L(w_u;D_r) - \min_{w} L(w;D_r)\right) \le Ck.
    \end{align}
    This completes the proof of Proposition~\ref{prop:newton}.
\end{proof}

At a high level, our information-theoretic lower bounds demonstrate why excess risk scaling linearly in $k$ is often unavoidable given incomplete access to $D_r$, while the upper bounds show that simple first- and second-order methods under regularity conditions achieve this order-wise optimal scaling.

\section{Retain/Forget Risks Decomposition for Binary Classification} \label{app:util-priv-risk-decomp-binary-classification}

We now derive the analogous decompositions of the retain and forget risks for binary classification with the cross-entropy loss
\begin{equation}
    \ell(\phi_w(x);y) = -y \log \phi_w(x) - (1-y) \log(1-\phi_w(x)),
\end{equation}
where $\phi_w(x) \in (0,1)$ outputs the predicted probability of class $1$. For $p, q \in (0,1)$, denote the binary entropy and the binary Kullback--Leibler divergence by
\begin{equation}
    H(p) := -p \log p - (1-p) \log(1-p), \qquad \KL(p \,\|\, q) := p \log \frac{p}{q} + (1-p) \log \frac{1-p}{1-q}.
\end{equation}
The decomposition exploits two elementary facts: (i) the cross-entropy loss is linear in its second argument $y$, and (ii) for any $p \in [0,1]$ and $q \in (0,1)$, the cross-entropy identity holds:
\begin{equation} \label{eq:bc:ce_identity}
    -p \log q - (1-p) \log(1-q) = H(p) + \KL(p \,\|\, q).
\end{equation}

\begin{proposition}[Retain risk decomposition; binary classification] \label{prop:util_risk_decomp:bc}
For binary classification, for every $P \in \Delta(S(\info))$ and each retained index $i$, define the conditional mean label $\tarutil_i(x|P) := \E_{D \sim P}[Y_i \mid X_i = x] \in [0,1]$. Then,
\begin{equation}
    \risk_\util(\info) \;=\; \max_{P \in \Delta(S(\info))} \left( \min_{w_u} \fit_\util(w_u;P) + \amb_\util(P) - \base_\util(P) \right),
\end{equation}
where
\begin{align}
    \fit_\util(w_u;P) &\;:=\; \E_{D \sim P} \sum_{(X_i,Y_i) \in D_r} \KL\bigl(\tarutil_i(X_i|P) \,\big\|\, \phi_{w_u}(X_i)\bigr), \\
    \amb_\util(P) &\;:=\; \E_{D \sim P} \sum_{(X_i,Y_i) \in D_r} H\bigl(\tarutil_i(X_i|P)\bigr), \quad \base_\util(P) \;:=\; \E_{D \sim P}\!\left[\min_w L(w;D_r)\right].
\end{align}
\end{proposition}

\begin{proof}
Fix $P \in \Delta(S(\info))$ and a deterministic $w_u$. For each retained sample $i$, conditioning on $X_i$ and using linearity of the cross-entropy loss in $Y_i$,
\begin{align}
    &\E_{D \sim P}\!\left[\ell(\phi_{w_u}(X_i);Y_i) \,\big|\, X_i\right] \notag\\*
    &\quad = -\E_{D \sim P}[Y_i \mid X_i] \log \phi_{w_u}(X_i) - \bigl(1-\E_{D \sim P}[Y_i \mid X_i]\bigr) \log(1-\phi_{w_u}(X_i)) \\
    &\quad = -\tarutil_i(X_i|P) \log \phi_{w_u}(X_i) - \bigl(1-\tarutil_i(X_i|P)\bigr) \log(1-\phi_{w_u}(X_i)) \\
    &\quad = H\bigl(\tarutil_i(X_i|P)\bigr) + \KL\bigl(\tarutil_i(X_i|P) \,\big\|\, \phi_{w_u}(X_i)\bigr),
\end{align}
where the last line uses identity \eqref{eq:bc:ce_identity}. Summing over $D_r$ derives
\begin{equation}
    \E_{D \sim P}[L(w_u;D_r)] = \fit_\util(w_u;P) + \amb_\util(P).
\end{equation}
By Lemma~\ref{lem:yao_minimax},
\begin{align}
    \risk_\util(\info) &= \max_{P \in \Delta(S(\info))} \min_{w_u} \E_{D \sim P}\bigl[L(w_u;D_r) - \min_w L(w;D_r)\bigr] \\
    &= \max_{P \in \Delta(S(\info))} \left( \min_{w_u} \fit_\util(w_u;P) + \amb_\util(P) - \base_\util(P) \right),
\end{align}
since $\amb_\util(P)$ and $\base_\util(P)$ are independent of $w_u$. This finishes the proof.
\end{proof}

\begin{proposition}[Forget risk decomposition; binary classification] \label{prop:priv_risk_decomp:bc}
For binary classification, for every $P \in \Delta(S(\info))$ and each forgetting index $i$, define the conditional mean prediction of the retrained model $\tarpriv_i(x|P) := \E_{D \sim P}[\phi_{w_r(D_r)}(x) \mid X_i = x] \in (0,1)$. Then,
\begin{equation}
    \risk_\priv(\info) \;=\; \max_{P \in \Delta(S(\info))} \left( \min_{w_u} \fit_\priv(w_u;P) + \amb_\priv(P) \right),
\end{equation}
where
\begin{align}
    \fit_\priv(w_u;P) &\;:=\; \E_{D \sim P} \sum_{(X_i,Y_i) \in D_f} \KL\bigl(\tarpriv_i(X_i|P) \,\big\|\, \phi_{w_u}(X_i)\bigr), \\
    \amb_\priv(P) &\;:=\; \E_{D \sim P} \sum_{(X_i,Y_i) \in D_f} H\bigl(\tarpriv_i(X_i|P)\bigr).
\end{align}
\end{proposition}

\begin{proof}
The forget loss is again the binary cross-entropy with the retrained model's predicted probability $\phi_{w_r(D_r)}(X_i) \in (0,1)$ acting as a soft label, and is linear in this argument. Conditioning on $X_i$,
\begin{align}
    &\E_{D \sim P}\!\left[\ell\bigl(\phi_{w_u}(X_i); \phi_{w_r(D_r)}(X_i)\bigr) \,\big|\, X_i\right] \notag\\*
    &\quad = -\tarpriv_i(X_i|P) \log \phi_{w_u}(X_i) - \bigl(1-\tarpriv_i(X_i|P)\bigr) \log(1-\phi_{w_u}(X_i)) \\
    &\quad = H\bigl(\tarpriv_i(X_i|P)\bigr) + \KL\bigl(\tarpriv_i(X_i|P) \,\big\|\, \phi_{w_u}(X_i)\bigr).
\end{align}
Summing over $D_f$ derives
\begin{equation}
    \E_{D \sim P} \sum_{(X_i,Y_i) \in D_f} \ell\bigl(\phi_{w_u}(X_i); \phi_{w_r(D_r)}(X_i)\bigr) = \fit_\priv(w_u;P) + \amb_\priv(P).
\end{equation}
By Lemma~\ref{lem:yao_minimax},
\begin{equation}
    \risk_\priv(\info) = \max_{P \in \Delta(S(\info))} \left( \min_{w_u} \fit_\priv(w_u;P) + \amb_\priv(P) \right),
\end{equation}
since $\amb_\priv(P)$ is independent of $w_u$.
\end{proof}

Since $\KL(\cdot \,\|\, \cdot) \ge 0$, the non-negativity of the fitting losses immediately yields lower bounds on the retain and forget risks parallel to Corollary~\ref{corr:lowerbound}:
\begin{equation}
    \risk_\util(\info) \ge \max_{P \in \Delta(S(\info))} \bigl(\amb_\util(P) - \base_\util(P)\bigr), \qquad \risk_\priv(\info) \ge \max_{P \in \Delta(S(\info))} \amb_\priv(P).
\end{equation}

\begin{remark}[Comparison with least-squares regression]
For least-squares regression, the ambiguity floors are the \emph{variances} of the retain labels and of the retrained-model predictions across feasible datasets. For binary classification, in contrast, they are the \emph{binary entropies} of the conditional mean label $\tarutil_i$ and the conditional mean retrained prediction $\tarpriv_i$.
\end{remark}

\end{document}